\documentclass[11pt]{article}

\usepackage[preprint]{acl}

\usepackage{times}
\usepackage{latexsym}
\usepackage[T1]{fontenc}
\usepackage[utf8]{inputenc}
\usepackage{microtype}
\usepackage{inconsolata}
\usepackage{graphicx}
\makeatletter\providecommand\captionof[1]{\def\@captype{#1}\caption}\makeatother
\usepackage{booktabs}
\usepackage{multirow}
\usepackage{amsmath}
\usepackage{amssymb}
\usepackage{xspace}
\usepackage{listings}
\usepackage{xcolor}
\usepackage{algorithm}
\usepackage{algpseudocode}

\newcommand{\toolname}{\textsc{Procedo}\xspace}
\newcommand{\osworldv}{OSWorld-Verified\xspace}
\newcommand{\eg}{e.g.,\xspace}

\newcommand{\metricA}{\textsf{A}\xspace}

\newcommand{\metricC}{\textsf{C}\xspace}
\newcommand{\metricD}{\textsf{D}\xspace}
\newcommand{\metricOpt}{Trajectory Optimality\xspace}

\newcommand{\metricPars}{Execution Efficiency\xspace}
\newcommand{\metricProg}{Milestone Progression\xspace}
\newcommand{\Sopt}{S_{\text{opt}}}

\newcommand{\Spars}{S_{\text{pars}}}
\newcommand{\Sprog}{S_{\text{prog}}}

\newcommand{\nTasks}{27}
\newcommand{\nModels}{15}
\newcommand{\nPassingTraces}{228}
\newcommand{\nFailingTraces}{148}
\newcommand{\nCoPassingTasks}{27}
\newcommand{\stepBucket}{15}

\newcommand{\domTP}{207}
\newcommand{\domTN}{104}
\newcommand{\domFP}{44}
\newcommand{\domFN}{21}
\newcommand{\domAcc}{82.7\%}
\newcommand{\domPrec}{82.5\%}
\newcommand{\domRec}{90.8\%}
\newcommand{\domFOne}{86.4\%}
\newcommand{\agreeOSWorld}{82.7\%}

\newcommand{\meanAThreeSpread}{7.5}
\newcommand{\medianAThreeSpread}{7}
\newcommand{\maxAThreeSpread}{14}

\newcommand{\headlineNCoPass}{10}
\newcommand{\headlineMinAThree}{1}
\newcommand{\headlineMaxAThree}{15}

\newcommand{\nTasksFifty}{219}
\newcommand{\nModelsFifty}{15}
\newcommand{\nPassingTracesFifty}{1656}

\newcommand{\nCoPassingTasksFifty}{219}

\newcommand{\meanAThreeSpreadFifty}{20.4}
\newcommand{\medianAThreeSpreadFifty}{15}
\newcommand{\maxAThreeSpreadFifty}{50}

\newcommand{\bestMeanAThreeFifty}{6.18}
\newcommand{\worstMeanAThreeFifty}{18.58}

\newcommand{\nCrossBucketTasks}{38}
\newcommand{\meanSubsumeFifteenInFifty}{0.72}
\newcommand{\meanCoverFiftyInFifteen}{0.83}
\newcommand{\meanJaccardCross}{0.61}
\newcommand{\nIdenticalDomTrees}{14}
\newcommand{\fracIdenticalDomTrees}{36.8\%}
\newcommand{\nPerfectFwdSubsume}{20}

\newcommand{\nPerfectRevSubsume}{25}

\newcommand{\nPathSubseq}{20}

\newcommand{\nativeFifteenAcc}{79.5\%}
\newcommand{\crossFifteenAcc}{73.4\%}
\newcommand{\nativeFiftyAcc}{83.2\%}
\newcommand{\crossFiftyAcc}{85.6\%}
\newcommand{\fracFlippedPredictions}{18.3\%}
\newcommand{\corrDomSizeConsFifteen}{$-0.51$}
\newcommand{\corrDomSizeConsFifty}{$-0.31$}
\newcommand{\corrJaccardMinCons}{$+0.59$}

\newcommand{\nHumanEvaluable}{195}
\newcommand{\nHumanSingleApp}{164}
\newcommand{\nHumanMultiApp}{31}
\newcommand{\smHumanExact}{26.7\%}
\newcommand{\smHumanWithinOne}{60.5\%}
\newcommand{\smHumanWithinTwo}{78.5\%}
\newcommand{\smHumanMeanDelta}{-0.74}
\newcommand{\smHumanMedianDelta}{0}
\newcommand{\smHumanMultiappMeanDelta}{-6.29}

\newcommand{\nLayerTwo}{196}

\newcommand{\layerTwoMedianHumanCov}{1.00}
\newcommand{\layerTwoMeanHumanCov}{0.72}
\newcommand{\layerTwoMedianAgentCov}{0.50}
\newcommand{\layerTwoMeanAgentCov}{0.46}
\newcommand{\layerTwoHumanCovFullN}{108}
\newcommand{\layerTwoHumanCovFullFrac}{55.1\%}
\newcommand{\layerTwoAgentCovZeroN}{21}
\newcommand{\layerTwoAgentCovZeroFrac}{10.7\%}
\newcommand{\layerTwoStepInflation}{2.0}

\newcommand{\shortcutVlc}{75.0\%}
\newcommand{\shortcutCalc}{32.3\%}
\newcommand{\shortcutWriter}{26.7\%}
\newcommand{\shortcutOS}{20.0\%}
\newcommand{\shortcutChrome}{0.0\%}

\newcommand{\nDtwRecords}{1656}
\newcommand{\corrAThreeTraceLen}{0.991}
\newcommand{\corrDtwTraceLen}{-0.028}
\newcommand{\corrDtwAThree}{0.009}

\newcommand{\confJaccardFifteen}{0.56}
\newcommand{\confJaccardFifty}{0.41}
\newcommand{\confDomAccFifteen}{0.50}
\newcommand{\confDomAccFifty}{0.37}
\newcommand{\nLowTrustFifteen}{8}
\newcommand{\nLowTrustFifty}{54}

\newcommand{\refGraphN}{24}
\newcommand{\refPassingMean}{8.4}
\newcommand{\refPassingMedian}{8}
\newcommand{\refPassingMin}{4}
\newcommand{\refPassingMax}{14}
\newcommand{\refConsensusMean}{6.7}
\newcommand{\refConsensusMedian}{7}
\newcommand{\refConsensusMin}{3}
\newcommand{\refConsensusMax}{10}
\newcommand{\refMergedMean}{5.9}
\newcommand{\refMergedMedian}{6}
\newcommand{\refMergedMin}{2}
\newcommand{\refMergedMax}{9}
\newcommand{\refVGMean}{10.4}
\newcommand{\refVGMedian}{10.5}
\newcommand{\refVGMin}{1}
\newcommand{\refVGMax}{21}
\newcommand{\refEGMean}{12.0}
\newcommand{\refEGMedian}{13}
\newcommand{\refEGMin}{0}
\newcommand{\refEGMax}{22}
\newcommand{\refVDMean}{2.3}
\newcommand{\refVDMedian}{2}
\newcommand{\refVDMin}{1}
\newcommand{\refVDMax}{6}
\newcommand{\refDomPathMean}{2.3}
\newcommand{\refDomPathMedian}{2}
\newcommand{\refDomPathMin}{1}
\newcommand{\refDomPathMax}{6}
\newcommand{\refLlmCallsMean}{59.4}
\newcommand{\refLlmCallsMedian}{64}
\newcommand{\refLlmCallsMin}{12}
\newcommand{\refLlmCallsMax}{90}
\newcommand{\refRatioMean}{0.32}
\newcommand{\refRatioMedian}{0.20}
\newcommand{\refRatioMin}{0.10}
\newcommand{\refRatioMax}{1.00}
\newcommand{\refDeepN}{5}
\newcommand{\refShallowN}{22}
\newcommand{\refVgVdPearson}{0.06}

\newcommand{\blnSharedTasks}{23}
\newcommand{\blnSharedTraces}{322}

\newcommand{\blnRefAccShared}{84.8\%}

\newcommand{\domAccShared}{83.5\%}

\newcommand{\domRecShared}{91.9\%}

\newcommand{\holdoutPosCovFifty}{88.6\%}
\newcommand{\holdoutPosCovFiftyNum}{194}
\newcommand{\holdoutPosCovFiftyDen}{219}
\newcommand{\holdoutPosCovFifteen}{85.2\%}
\newcommand{\holdoutPosCovFifteenNum}{23}
\newcommand{\holdoutPosCovFifteenDen}{27}

\newcommand{\nSweepTasks}{10}
\newcommand{\nSweepFlat}{4}

\newcommand{\rqNineNmatched}{12}
\newcommand{\rqNineSpearman}{0.74}
\newcommand{\rqNineSpearmanP}{0.006}
\newcommand{\rqNinePearson}{0.77}
\newcommand{\rqNinePearsonP}{0.004}

\newcommand{\corrSoptTraceLen}{-0.67}
\newcommand{\rsqSoptTraceLen}{0.44}

\newcommand{\corrAThreeTraceLenFifteen}{0.976}
\newcommand{\corrDtwTraceLenFifteen}{0.037}

\newcommand{\nAppsFifteen}{3}
\newcommand{\nAppsFifty}{10}

\newcommand{\mcnemarP}{0.71}
\newcommand{\mcnemarDomWins}{31}
\newcommand{\mcnemarRefWins}{35}
\newcommand{\rqNineSpearmanCIlo}{0.30}
\newcommand{\rqNineSpearmanCIhi}{0.93}

\newcommand{\blnLevAcc}{71.5\%}
\newcommand{\blnLevFOne}{80.4\%}
\newcommand{\blnBleuAcc}{61.7\%}
\newcommand{\blnBleuFOne}{75.9\%}
\newcommand{\blnRougeAcc}{75.3\%}
\newcommand{\blnRougeFOne}{81.2\%}
\newcommand{\seqLevSoptRho}{0.40}
\newcommand{\seqRougeSoptRho}{0.39}
\newcommand{\nSeqCoPass}{228}

\newcommand{\ablAdmitted}{23}
\newcommand{\ablTotal}{27}
\newcommand{\ablDropped}{4}
\newcommand{\ablGenVDmean}{7.7}
\newcommand{\ablTCVDmean}{2.1}
\newcommand{\ablGenVGmean}{14.5}
\newcommand{\ablTCVGmean}{10.7}
\newcommand{\ablVDdelta}{+5.5}
\newcommand{\ablVDbigger}{20}
\newcommand{\ablExTask}{f79439ad}
\newcommand{\ablExGenVD}{23}
\newcommand{\ablExTCVD}{2}

\newcommand{\rqSixNItems}{24}

\newcommand{\rqSixAccN}{21}

\newcommand{\rqSixAccPct}{90\%}
\newcommand{\rqSixTauSopt}{0.79}

\newcommand{\rqSixKappa}{0.81}
\newcommand{\rqSixKappaThree}{0.66}

\newcommand{\rqSixAccTwoN}{19}
\newcommand{\rqSixAccTwoPct}{95\%}
\newcommand{\rqSixTauSoptTwo}{0.73}

\newcommand{\rqSixTauStepsTwo}{0.90}
\newcommand{\rqSixShortWinsTwo}{18}
\newcommand{\rqSixShortNTwo}{18}

\newcommand{\judgeN}{100}
\newcommand{\judgeAgreeOne}{67\%}
\newcommand{\judgeKappaOne}{0.34}
\newcommand{\judgeAgreeTwo}{69\%}
\newcommand{\judgeKappaTwo}{0.38}
\newcommand{\judgeHumanKappa}{0.69}
\newcommand{\judgeHumanAgree}{86}
\newcommand{\judgeConsRight}{61}
\newcommand{\judgeConsPct}{71\%}
\newcommand{\judgeSameRight}{39}
\newcommand{\judgeSameN}{45}
\newcommand{\judgeDiffRight}{22}
\newcommand{\judgeDiffN}{41}

\newcommand{\blnSeqTraces}{376}

\newcommand{\hoDomSharedAcc}{73.8\%}
\newcommand{\hoDomSharedPrec}{57.5\%}
\newcommand{\hoDomSharedRec}{80.6\%}
\newcommand{\hoDomSharedFOne}{67.1\%}
\newcommand{\hoRefSharedAcc}{73.8\%}
\newcommand{\hoRefSharedPrec}{61.0\%}
\newcommand{\hoRefSharedRec}{58.1\%}
\newcommand{\hoRefSharedFOne}{59.5\%}
\newcommand{\hoLlmSharedAcc}{66.3\%}
\newcommand{\hoLlmSharedPrec}{49.5\%}
\newcommand{\hoLlmSharedRec}{72.6\%}
\newcommand{\hoLlmSharedFOne}{58.8\%}
\newcommand{\hoDomSeqAcc}{72.4\%}
\newcommand{\hoDomSeqPrec}{56.0\%}
\newcommand{\hoDomSeqRec}{76.7\%}
\newcommand{\hoDomSeqFOne}{64.7\%}
\newcommand{\hoLevAcc}{69.2\%}
\newcommand{\hoLevPrec}{52.4\%}
\newcommand{\hoLevRec}{74.0\%}
\newcommand{\hoLevFOne}{61.4\%}
\newcommand{\hoBleuAcc}{65.2\%}
\newcommand{\hoBleuPrec}{48.1\%}
\newcommand{\hoBleuRec}{68.5\%}
\newcommand{\hoBleuFOne}{56.5\%}
\newcommand{\hoRougeAcc}{68.3\%}
\newcommand{\hoRougePrec}{51.3\%}
\newcommand{\hoRougeRec}{82.2\%}
\newcommand{\hoRougeFOne}{63.2\%}
\newcommand{\hoSharedN}{187}
\newcommand{\hoSeqN}{221}

\newcommand{\hoMcnemarP}{1.00}

\newcommand{\archivePassFifteen}{27.2\%}
\newcommand{\archivePassFifty}{36.5\%}
\newcommand{\admittedPassFifty}{54.8\%}
\newcommand{\coPassPerTaskFifteen}{8.4}
\newcommand{\coPassPerTaskFifty}{7.6}
\newcommand{\rqSixTauSteps}{0.72}
\newcommand{\rqSixShortWins}{20}
\newcommand{\rqSixShortN}{21}

\newcommand{\lcEtaRawDtw}{0.06}
\newcommand{\lcEtaResDtw}{0.05}
\newcommand{\lcEtaRawSopt}{0.10}
\newcommand{\lcEtaResSopt}{0.02}

\newcommand{\lcAgentRhoLenAThree}{0.98}

\newcommand{\nFailSplit}{148}
\newcommand{\fracFailStart}{58.8\%}
\newcommand{\fracFailPartway}{14.9\%}
\newcommand{\fracFailAll}{26.4\%}

\newcommand{\refTotalFifteen}{27}

\newcommand{\refSingleFifteen}{2}
\newcommand{\refDeepCountFifty}{70}
\newcommand{\refTotalFifty}{219}
\newcommand{\refDeepPctFifty}{32\%}
\newcommand{\refSingleFifty}{9}

\newcommand{\aThreeExcessPctFifteen}{90\%}
\newcommand{\aThreeExcessPctFifty}{81\%}

\newcommand{\fuWinRateRhoDtw}{0.94}

\newcommand{\fuTaskPairs}{6{,}041}
\newcommand{\fuFERhoDtw}{0.95}

\newcommand{\fuFOneDiffFinal}{+0.08}
\newcommand{\fuFOneDiffFinalCI}{[$-$0.05, 0.21]}
\newcommand{\fuFOneDiffSeq}{+0.02}
\newcommand{\fuFOneDiffSeqCI}{[$-$0.08, 0.11]}

\newcommand{\hoTrajSharedAcc}{67.4\%}
\newcommand{\hoTrajSharedPrec}{50.5\%}
\newcommand{\hoTrajSharedRec}{80.6\%}
\newcommand{\hoTrajSharedFOne}{62.1\%}
\newcommand{\hoTrajSharedMcNemarP}{0.12}

\newcommand{\failFiftyN}{542}
\newcommand{\failFiftyTasks}{70}
\newcommand{\failFiftyStart}{61.6\%}
\newcommand{\failFiftyPartway}{30.3\%}
\newcommand{\failFiftyAll}{8.1\%}

\newcommand{\soptAgentRhoLen}{$-0.92$}
\newcommand{\scN}{21}
\newcommand{\scOtherN}{174}
\newcommand{\scDtw}{0.22}
\newcommand{\scDtwOther}{0.10}
\newcommand{\scLen}{5}
\newcommand{\scLenOther}{7}
\newcommand{\scAThree}{4}
\newcommand{\scAThreeOther}{5}
\newcommand{\scDtwP}{0.04}
\newcommand{\cpN}{187}
\newcommand{\cpDisagree}{62}
\newcommand{\cpDomRight}{31}
\newcommand{\cpBothPrec}{71.4\%}
\newcommand{\cpDomPrec}{57.5\%}
\newcommand{\cpBothAcc}{76.5\%}

\newcommand{\loaoSelfAdv}{0.028}            %
\newcommand{\loaoSelfAdvPFifty}{10^{-50}}
\newcommand{\loaoSelfAdvPFifteen}{10^{-8}}
\newcommand{\loaoRhoFifty}{0.83}            %
\newcommand{\loaoTauFifty}{0.70}
\newcommand{\loaoRhoFifteen}{0.81}
\newcommand{\loaoTauFifteen}{0.63}
\newcommand{\loaoKwPFifty}{10^{-15}}        %
\newcommand{\loaoKwPFifteen}{0.002}
\newcommand{\loaoIdealChangedFifty}{139}
\newcommand{\loaoTracesFifty}{1{,}656}
\newcommand{\loaoIdealChangedFifteen}{11}
\newcommand{\loaoTracesFifteen}{228}
\newcommand{\loaoAThreeRhoFifty}{0.99}
\newcommand{\loaoAThreeRhoFifteen}{1.00}
\newcommand{\loaoSoptRhoFifty}{0.99}
\newcommand{\loaoSoptRhoFifteen}{0.94}
\newcommand{\loaoDtwLenPooled}{0.05}        %
\newcommand{\dtwLenWithinPaper}{-0.30}      %
\newcommand{\dtwLenWithinLoao}{-0.18}

\newcommand{\nonMergedN}{423}
\newcommand{\nonMergedRhoDtw}{0.10}
\newcommand{\nonMergedRhoDtwLoao}{0.47}
\newcommand{\nonMergedRhoAThree}{0.44}
\newcommand{\nonMergedRhoSopt}{0.49}

\newcommand{\thrRhoMinFifty}{0.975}
\newcommand{\thrRhoMinFifteen}{0.982}
\newcommand{\cliqueRhoFifteen}{0.99--1.00}
\newcommand{\cliqueRhoFifty}{0.90--0.94}
\newcommand{\cliqueChangedFifteen}{7}
\newcommand{\cliqueChangedFifty}{85--92}
\newcommand{\cliqueAdmFifteen}{24}
\newcommand{\cliqueAdmFifty}{166}
\newcommand{\cliqueAdmRhoFifteen}{0.97--0.99}
\newcommand{\cliqueAdmRhoFifty}{0.88--0.93}
\newcommand{\consDensityFifteen}{94\%}
\newcommand{\consDensityFifty}{87\%}
\newcommand{\consNotCompleteFifty}{94}
\newcommand{\fourTasksFifteen}{25}
\newcommand{\fourTasksFifty}{189}
\newcommand{\fourRhoLoaoFifteen}{0.98}
\newcommand{\fourRhoLoaoFifty}{0.99}

\newcommand{\fourSelfAdv}{0.024}
\newcommand{\fourLoaoVsPaperFifty}{0.91}
\newcommand{\fourLoaoVsPaperFifteen}{0.77}

\newcommand{\pathBestVsLoaoFifty}{0.83}
\newcommand{\pathBestVsLoaoFifteen}{0.85}
\newcommand{\pathBestVsPaperFifty}{0.69}
\newcommand{\pathBestVsPaperFifteen}{0.52}
\newcommand{\pathBestLenWithin}{-0.01}
\newcommand{\pathShortVsLoaoFifty}{0.49}
\newcommand{\pathShortVsLoaoFifteen}{0.73}
\newcommand{\pathShortVsPaperFifty}{0.39}
\newcommand{\pathShortVsPaperFifteen}{0.49}
\newcommand{\pathShortLenWithin}{+0.14}

\newcommand{\peerMeanRho}{0.84}
\newcommand{\peerMinRho}{0.68}
\newcommand{\peerMeanLen}{0.17}
\newcommand{\peerMinLen}{0.26}

\newcommand{\elN}{54}
\newcommand{\elNFifteen}{19}
\newcommand{\elNFifty}{35}
\newcommand{\elNTied}{46}
\newcommand{\elSignAgree}{45}
\newcommand{\elSignAgreePct}{83.3\%}
\newcommand{\elKappa}{0.31}
\newcommand{\elMutualTies}{40}
\newcommand{\elOpposite}{2}
\newcommand{\elTiedDecisive}{8}
\newcommand{\elTiedAgree}{4}
\newcommand{\elTiedP}{1.0}
\newcommand{\elTiedTau}{-0.05}

\newcommand{\elTiedLongDecisive}{6}
\newcommand{\elTiedLongAgree}{3}
\newcommand{\elPaperAgree}{3}
\newcommand{\elBestAgree}{4}
\newcommand{\elAllDecisive}{12}
\newcommand{\elAllAgree}{5}
\newcommand{\elAllP}{0.77}

\newcommand{\pilotTauDtwOne}{-0.03}
\newcommand{\pilotTauDtwTwo}{0.10}
\newcommand{\pilotTauDtwLoaoOne}{0.13}
\newcommand{\pilotTauDtwLoaoTwo}{0.15}

\newcommand{\caseDtwOpencua}{0.341}
\newcommand{\caseDtwClaudeFour}{0.159}

\newcommand{\interMilestoneFifteen}{5}
\newcommand{\interMilestoneFifty}{70}
\newcommand{\softFifteen}{21}
\newcommand{\softFifty}{131}

\renewcommand{\nCrossBucketTasks}{26}
\renewcommand{\meanSubsumeFifteenInFifty}{0.83}
\renewcommand{\meanCoverFiftyInFifteen}{0.78}
\renewcommand{\meanJaccardCross}{0.68}
\renewcommand{\nIdenticalDomTrees}{12}
\renewcommand{\fracIdenticalDomTrees}{46.2\%}
\renewcommand{\nPerfectFwdSubsume}{17}
\renewcommand{\nPerfectRevSubsume}{16}
\renewcommand{\nPathSubseq}{17}
\renewcommand{\nativeFifteenAcc}{77.8\%}
\renewcommand{\crossFifteenAcc}{72.3\%}
\renewcommand{\nativeFiftyAcc}{80.9\%}
\renewcommand{\crossFiftyAcc}{82.2\%}
\renewcommand{\fracFlippedPredictions}{17.4\%}
\renewcommand{\corrJaccardMinCons}{$+0.47$}

\newcommand{\loaoBestDtw}{0.136}
\newcommand{\loaoBestDtwAgent}{Claude-4-Sonnet}
\newcommand{\loaoWorstDtw}{0.280}
\newcommand{\loaoWorstDtwAgent}{AutoGLM}
\newcommand{\loaoBestDtwFifteen}{0.145}
\newcommand{\loaoBestDtwFifteenAgent}{Jedi-7B-4o}
\newcommand{\loaoWorstDtwFifteen}{0.239}
\newcommand{\loaoWorstDtwFifteenAgent}{UI-TARS-1.5-7B-v1}
\renewcommand{\bestMeanAThreeFifty}{6.39}

\title{Procedo: Learning Process References from Passing Runs to Evaluate Computer-Use Agents}

\author{
  Reshabh K Sharma$^{*}$ \\
  University of Washington \\
  Seattle, WA, USA \\
  \texttt{reshabh@cs.washington.edu} \\\And
  Gaurav Mittal \quad Yu Hu \\
  Microsoft \\
  Redmond, WA, USA \\
  \texttt{\{Gaurav.Mittal,\,yuhu\}@microsoft.com} \\
}

\begin{document}
\twocolumn[{%
\renewcommand\twocolumn[1][]{#1}%
\maketitle
\vspace{-2.4em}
\begin{center}
  \includegraphics[width=\textwidth]{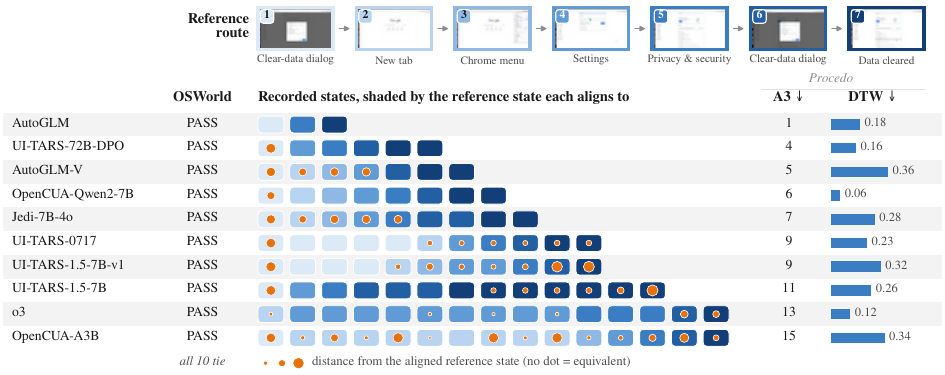}
  \captionof{figure}{The ten agents that pass the Amazon-privacy task of \osworldv{} at a 15-step budget, all with the same benchmark score. Top: the reference route that DTW aligns against, the longest path through the state machine \toolname{} merges from passing traces. Each row shows the states one agent recorded, shaded by the route state each aligns to, with a dot sized by its distance from that state. The agents take 3 to 15 states, and their extra states (A3) and DTW against the full reference rank them differently.}
  \label{fig:teaser}
\end{center}
\vspace{0.6em}
}]
{\renewcommand{\thefootnote}{\fnsymbol{footnote}}\footnotetext[1]{Work done while at Microsoft.}}

\begin{abstract}
Computer-use and web agents act on the user interface of a desktop or a browser through clicks, scrolls, keystrokes, and other native input events. They are evaluated almost entirely by task success through a hand-written predicate over the final state of the environment or an LLM judge that reads the agent's trace. The resulting pass-or-fail bit hides how two passing agents or two failing agents differ in behavior. It also fades on long-running tasks because more agents tie as the step budget grows.
\toolname{} is an evaluation framework that scores how an agent reaches the goal and not only whether it does. From three or more passing traces of a task it learns a reference state machine and the milestones that every passing run visits, without hand-written checkpoints. Against this reference it scores how economically a passing run reaches the goal, how closely it follows the routes of the reference, and how far along the milestones a failing run gets.
We evaluate \toolname{} on \osworldv{} runs from \nModels{} agents at step budgets of \stepBucket{} and 50. The process metrics separate agents that the benchmark scores as tied, even when each agent is scored against a reference built without its own runs. On runs outside its merge set the reference's pass decision agrees with the benchmark's checker as well as the strongest final-screenshot and sequence baselines do. Code is available at \url{https://github.com/reSHARMA/Procedo}.
\end{abstract}

\section{Introduction}
\label{sec:intro}

Computer-use agents observe a desktop through screenshots and act on it through clicks, scrolls, and keystrokes~\cite{hu2024dawn} while web agents observe a browser through screenshots or the DOM and act through native browser events~\cite{zhou2024webarena}. Both are evaluated almost entirely by task success. The check is either a hand-written predicate over the final state of the environment or an LLM judge that reads the agent's trace. Either way the community compares two agents by one binary pass-or-fail result per task. This result treats every passing run as equivalent and every failing run as equivalent even though their trajectories can differ in ways that matter to a practitioner choosing between agents. Two passing runs can spend very different fractions of their budget and two failing runs can stop one milestone short of the goal or never leave the first screen. The point where a failing run left the successful path also goes unrecorded.

The binary result also fades on long-running tasks. As the step budget grows a capable agent usually finds some way to finish and more agents tie on each task. A benchmark scored only this way risks becoming uninformative even as the agents it ranks get better. The same signal also limits what can be optimized. An agent scored only on its final state cannot be trained toward intermediate milestones through milestone-level reward shaping~\cite{ng1999policy} for reinforcement learning or milestone-level supervision for fine-tuning.

Consider the Amazon-privacy task from OSWorld~\cite{xie2024osworld} where \headlineNCoPass~agents satisfy the official success check at a 15-step budget yet their trajectories differ widely in how far they wander from the ideal successful path. The number of extra states each trajectory visits beyond that path ranges from \headlineMinAThree{} to \headlineMaxAThree{} across these agents. Across all \nCoPassingTasks~tasks at that budget the cleanest and the messiest passer differ by \meanAThreeSpread~extra states on average. The official benchmark scores every one of them as a tie (Figure~\ref{fig:teaser}).

Techniques that look beyond final-state verification come from neighboring domains and each exposes a gap when adapted to UI-agent traces. Assertion and record-and-replay oracles~\cite{pezze2008software,memon2016recordreplay} demand exact specifications and break under the legitimate non-determinism of UI traces. Visual regression tools~\cite{sparkbox2019visual,vitestVisualRegression} compare individual screenshots in isolation and ignore execution flow. Machine-learning oracles~\cite{fontes2021mloracles} need thousands of labeled examples and produce opaque verdicts. Sequence-similarity scores over serialized actions such as string-edit distance~\cite{levenshtein1966binary}, BLEU~\cite{papineni2002bleu}, and ROUGE~\cite{lin2004rouge} require an exact reference and penalize valid alternative paths that reach the same milestones through different keystrokes or clicks.

\toolname{} is a framework that scores a candidate trajectory against a reference learned from three or more passing traces. The reference orders the milestones that every successful run must reach and is inferred from the passing traces of a task under task-aware equivalence as shown in Figure~\ref{fig:pipeline} and described in Section~\ref{sec:approach}. The task instruction decides which screen differences matter. Without it \ablDropped{} of \ablTotal{} references fail to form and the dominator trees grow from \ablTCVDmean{} to \ablGenVDmean{} milestones on average (Section~\ref{sec:rq-ablation}). The construction assumes only that a run can be logged as a sequence of states. From this reference we define process metrics for passing and failing runs. For a passing run \toolname{} reports its \emph{economy}, the number of states it visits beyond the ideal milestone path, and its \emph{route conformance}, the dynamic-time-warping distance between its screens and the routes the reference runs took. For a failing run it reports how far along the milestone sequence the run got and the milestone at which it stopped.

We evaluate \toolname{} on \osworldv{} runs of \nModels{} agents at each of two step budgets, \stepBucket{} and 50. Route conformance spreads apart the agents that pass each task at 50 steps (\coPassPerTaskFifty{} on average) about twofold even though the benchmark scores them as tied, and it does so when each agent is scored against a reference built without its own runs and after trace length is controlled for. On one task it flags an agent that passes the checker after saving a password the user never asked for, which neither the checker nor the step count catches. The reference's pass decision agrees with the benchmark checker on runs outside its merge set as well as the strongest final-screenshot and sequence-similarity baselines do.

The contributions of this work are:
\begin{enumerate}
    \setlength{\itemsep}{0pt}
    \item A framework for automatically generating per-task references from three or more passing traces for a UI agent task, released as open-source software\footnote{\url{https://github.com/reSHARMA/Procedo}}.
    \item Process metrics that score how economically a passing run reaches the goal, how closely it follows the reference routes, and where along the learned milestones a failing run stops.
    \item An evaluation on \osworldv{} traces showing that the metrics separate agents the binary result ties, even when each agent is scored against a reference built without its own runs.
\end{enumerate}

\section{Design}
\label{sec:approach}
\label{sec:ground-truth}

\begin{figure*}[t]
  \centering
  \includegraphics[width=\textwidth]{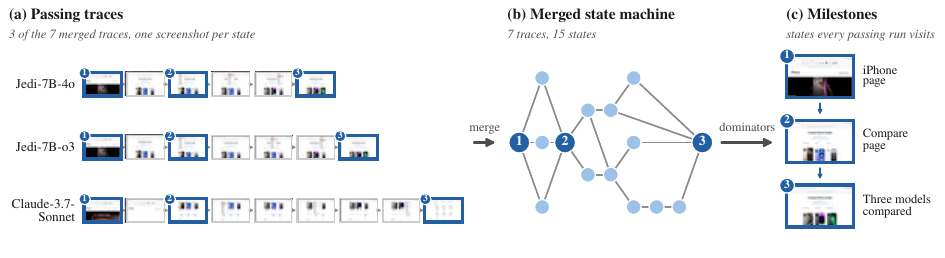}
  \caption{\toolname{} on the \osworldv{} task ``Compare iPhone 15 Pro Max with iPhone 14 Pro Max and iPhone 13 Pro Max'' at a 15-step budget. (a)~Three of the seven passing traces merged into the reference, one screenshot per state. (b)~Merging the seven traces under task-aware equivalence gives a state machine with 15 states. (c)~Its dominator tree keeps three milestones, numbered in every panel, that every passing run must visit. Candidate traces are scored against these milestones (Section~\ref{sec:metrics}).}
  \label{fig:pipeline}
\end{figure*}

\toolname{} turns three or more known-passing traces into a reference and scores any new trace against it. The pipeline assumes only that each trace is a sequence of observable states paired with the actions taken between them. Figure~\ref{fig:pipeline} shows the pipeline from left to right. \toolname{} first lifts each passing trace into a prefix-tree acceptor (PTA)~\cite{oncina1992rpni} whose nodes are observed states and whose edges are the actions taken between them. It then merges these PTAs into one state machine that overlays the passing traces so that states they share collapse to one node. A dominator-tree construction~\cite{lengauer1979fast,cooper2001simple} then extracts from this graph the states that every passing run must visit. \toolname{} scores a candidate trace by aligning its state sequence to the dominator tree and derives the process metrics from this alignment. The rest of this section details the reference construction. Section~\ref{sec:metrics} defines the metrics and Section~\ref{sec:eval} evaluates \toolname{} on \osworldv{}.

\subsection{Prefix-Tree Aggregation}

A passing trace of a computer-use or browser agent is a linear sequence of
screenshots paired with the action taken at each step. Merging two PTAs
requires an equivalence judgment on states. Equivalent states collapse to a single
node and divergent states extend the tree, so traces that share an identical prefix of states
share the same path out of the root and branch only at the first state where they differ.
The merge keeps every transition observed in the input PTAs and adds none that no trace
exhibited. The merged graph therefore contains only observed transitions and stays grounded in observed
behavior rather than in a learned generative model.

\subsection{Multi-Tiered State Equivalence}

State equivalence runs in two tiers. The visual tier uses a perceptual
hash~\cite{zauner2010phash} for a fast structural fingerprint and the structural
similarity index~\cite{wang2004ssim} to score local texture and layout. A pair that the visual tier confidently merges needs no LLM call. This deterministic check is fast but
cannot tell whether a small visual difference such as a single missing icon is cosmetic or
task-critical. All other pairs therefore escalate to the semantic tier where a multimodal LLM
judge compares the two screenshots under task-specific equivalence criteria. Appendix~\ref{app:equiv} describes how the criteria are derived from the task instruction.

\subsection{Consensus and Holdout}

Passing traces from different agents can end on different final screens such as a confirmation message that is still showing or an application that is already closed. Merging across such endings would add spurious states to the reference. \toolname{} therefore compares the final states of all passing traces in pairs under the task criteria and refines the criteria from the mismatches before comparing them again. The largest group of traces that agree becomes the consensus set. \toolname{} merges all but one consensus trace and holds one out to check the reference on a passing run it never saw. A task is admitted only when at least three traces agree so that at least two can be merged and one held out. Appendix~\ref{app:construction} gives the details and Algorithm~\ref{alg:reference} the full procedure.

\subsection{Dominator Extraction}

The merged state machine encodes every state that any consensus trace visited
including loading screens, optional menus, and redundant detours. Not every such state
is required for success. \toolname{} separates mandatory milestones from incidental ones
by computing the dominator tree of the merged graph rooted at the initial state with the
iterative data-flow algorithm of \citet{cooper2001simple}. A node $d$ dominates a node $n$ when
every path from the root to $n$ passes through $d$. The dominator subtree that spans the
initial state and the final states therefore lists the states that every successful
run must visit on its way to a final state in the order it must visit them.

\section{Process Metrics}
\label{sec:metrics}

\toolname{} scores every candidate trace of a task against its merged state machine and dominator subtree. A process metric scores how a run reached its outcome rather than only whether it did. Passing and failing traces reveal different aspects of agent behavior, so two metric families score passing traces and one scores failing traces. Each family yields raw counts and one normalized component score in $[0, 1]$ (Appendix~\ref{app:metrics}).

\subsection{\metricOpt{} (Family \metricA, Passing Trace)}
\label{sec:metric-opt}

A trace that passes the task can still pass messily. \emph{\metricOpt} scores a passing trace with two measures that answer different questions, namely how much extra work the run did and whether it followed the routes the reference runs took.

\paragraph{Economy.} The \emph{distance from ideal} (\texttt{A3\_distance\_from\_ideal}, A3 hereafter) counts the extra work. \toolname{} takes the shortest root-to-terminal path through the dominator subtree, which is the sequence of mandatory milestones, as the ideal trajectory of length
\texttt{A3\_ideal\_path\_len}. A3 is the edit cost of bringing the candidate trace onto the ideal path. It sums the trace states off the ideal path (insertions) and the ideal states the trace never visited (deletions). The component score normalizes A3 by ideal-path length so
that long and short tasks combine on the same scale,
\begin{equation}
\Sopt = \frac{1}{1 + A3 / \texttt{A3\_ideal\_path\_len}}.
\label{eq:sopt}
\end{equation}
Lower A3 means a cleaner pass. A trace that retraces the ideal path exactly scores
$\Sopt = 1$ and a trace whose A3 is twice the ideal-path length scores $\Sopt = 1/3$.
A3 is in effect a count of excess states measured against a route learned from the passing traces rather than annotated. On \aThreeExcessPctFifteen{} of passing traces at \stepBucket{} steps and \aThreeExcessPctFifty{} at 50 steps it equals the trace length minus the ideal-path length. Because A3 counts recorded states it is sensitive to logging cadence. Appendix~\ref{app:metrics} defines two auxiliary counts, excursions and revisits.

\paragraph{Route conformance.} The second measure asks whether the run followed the routes of the reference. It is the dynamic-time-warping (DTW) cost~\cite{sakoe1978dynamic} of aligning the candidate's per-step state sequence to the longest root-to-terminal path through the merged state machine under a perceptual state distance (Appendix~\ref{app:metrics}). DTW does not count steps, so a run that repeats screens along the reference route is charged little while a run that visits screens the reference never saw is charged for each of them. An agent whose own runs were merged into the reference would be compared partly against itself, so we score each agent against a reference rebuilt without its runs (Section~\ref{sec:rq-setup}).

\paragraph{When economy and conformance disagree.} They disagree most on a valid shortcut. A run that reaches the goal in few states through a route no reference run took scores well on economy and poorly on conformance. DTW also charges an unrequested side effect in the same way as a harmless shortcut or a cosmetic layout change, so a high DTW marks a run worth inspecting (Section~\ref{sec:rq-views}). Low DTW is the property to ask for when auditing for side effects or adherence to a standard workflow, and economy is the property to ask for when speed matters and inspection confirms that a shortcut has no side effects.

\subsection{\metricPars{} (Family \metricC, Passing Trace vs Dominator Tree)}
\label{sec:metric-pars}

The state machine includes every detour the consensus passers took whereas the dominator
subtree retains only the mandatory milestones. A passing trace can therefore visit the milestones in a tight sequence or with long optional excursions in between. \emph{\metricPars} quantifies that efficiency.
Appendix~\ref{app:metrics} defines two of its counts, the steps between consecutive milestones and the returns to an already cleared milestone. The component score builds on the third count. Each trace step is labeled
critical if it matches a dominator node and optional otherwise. \texttt{C3\_critical\_steps}
and \texttt{C3\_optional\_steps} count the two labels and the \emph{optional share}
(\texttt{C3\_ratio\_optional}) is the fraction of trace steps spent off the mandatory milestones.
The component score is $\Spars = 1 - \texttt{C3\_ratio\_optional}$.

\subsection{\metricProg{} (Family \metricD, Failing Trace vs Dominator Tree)}
\label{sec:metric-prog}
\label{sec:metric-expl}

A failing trace still carries information about how far the agent got. \emph{\metricProg} grants partial credit for mandatory milestones that the failing trace cleared. The count \emph{milestone progress} (\texttt{D1\_partial\_credit\_percent},
D1 hereafter) is the length of the longest prefix of the milestone sequence that the trace covers in order, as a percentage of the milestone count. The component score is $\Sprog = D1/100$. Two diagnostic counts accompany it. The \emph{bottleneck} is the first milestone the trace did not reach, so failing traces group by the screen at which they stalled
rather than collapsing into a single
undifferentiated failure count. The \emph{exploration volume} records how many states the failing trace visited. On a task whose dominator tree keeps only the initial and final states, milestone progress can only tell a run that never left the initial state from one that reached the end (Section~\ref{sec:rq-fail}).

\section{Evaluation on OSWorld}
\label{sec:eval}

We evaluate \toolname{} on publicly released \osworldv{}~\cite{xie2024osworld,osworldverified} runs from \nModels{} computer-use agents per step budget. Each trace is a sequence of screenshots paired with primitive input events and each task carries a natural-language instruction, which is the input \toolname{} consumes. We answer six research questions. \mbox{RQ1--RQ3} test whether the metrics separate agents and rest on a sound reference, and \mbox{RQ4--RQ6} examine what the metrics reveal and what they depend on.

\noindent\begin{tabular}{@{}r@{\ }p{0.80\columnwidth}@{}}
\textbf{RQ1.} & Do the process metrics separate agents that the binary result ties? \\
\textbf{RQ2.} & Do the process metrics agree with human judgments of trajectory quality? \\
\textbf{RQ3.} & Does the learned reference encode the benchmark's notion of success? \\[4pt]
\textbf{RQ4.} & What do the two measures of trajectory optimality each capture? \\
\textbf{RQ5.} & What do the failing-trace metrics reveal about where agents fail? \\
\textbf{RQ6.} & Does conditioning state equivalence on the task instruction matter? \\
\end{tabular}

\subsection{Setup}
\label{sec:rq-setup}

The run archives cover agent-step budgets of \stepBucket{} and 50 steps. A task enters the evaluation when at least three of its passing traces agree on the final state (Section~\ref{sec:ground-truth}). At \stepBucket{} steps \nTasks{} tasks qualify. At 50 steps \nTasksFifty{} tasks qualify and cover all \nAppsFifty{} applications. Few tasks collect three agreeing passers at \stepBucket{} steps, so that set spans \nAppsFifteen{} applications and is mostly Chrome. Requiring four agreeing traces instead leaves \fourTasksFifteen{} and \fourTasksFifty{} tasks, and all main findings also hold on that pool (Appendix~\ref{sec:eval-rq7}). We score \nPassingTraces{} passing and \nFailingTraces{} failing traces at \stepBucket{} steps. At 50 steps we score \nPassingTracesFifty{} passing traces. When the agreeing passers of a task reach the goal by different routes and share no intermediate screen, \toolname{} keeps only the initial and final states rather than inventing a milestone they do not share (Appendix~\ref{app:stats}). Such tasks are scored mainly by the passing-trace metrics. On the \failFiftyTasks{} tasks that keep an intermediate milestone at 50 steps we also convert the failing runs into PTAs and score \failFiftyN{} failing traces against the references. The semantic equivalence tier uses GPT-5.2-chat~\cite{openai2025gpt52}, and we access all models using Microsoft Azure. The verdict of the \osworldv{} checker serves as the outcome label. Appendix~\ref{app:setup} lists the agents and thresholds and reports the size of the learned references.

\paragraph{Scoring without self-inclusion.} The traces that build a reference come from the agents being ranked, so an agent whose runs were merged would be compared partly against itself. Every node of the merged state machine records which agents' screenshots it holds. To score an agent we drop its screenshots and the nodes that only its traces support, rebuild the edges from the other agents' traces, and recompute the reference routes and the ideal milestone path. The merge decisions, consensus sets and task admission stay those of the full reference. Unless noted, all DTW, A3 and $\Sopt$ values below use this leave-one-agent-out (LOAO) scoring. Removing an agent's own states raises the DTW of its merged traces by \loaoSelfAdv{} on average at 50 steps ($p<\loaoSelfAdvPFifty$, and $p<\loaoSelfAdvPFifteen$ at \stepBucket{} steps), which is the advantage LOAO removes. It changes the ideal path behind A3 for only \loaoIdealChangedFifty{} of \loaoTracesFifty{} passing traces at 50 steps and \loaoIdealChangedFifteen{} of \loaoTracesFifteen{} at \stepBucket{} steps.

\subsection{RQ1: Separating Tied Agents}
\label{sec:rq-separate}

Agents that pass the same task are tied under the binary result. On average \coPassPerTaskFifteen{} agents pass each task at \stepBucket{} steps and \coPassPerTaskFifty{} at 50 steps. Ties also grow with the budget because the same agents pass \archivePassFifteen{} of all archived runs at \stepBucket{} steps and \archivePassFifty{} at 50 steps.

\begin{table*}[t]
\centering
\small
\setlength{\tabcolsep}{4pt}
\begin{tabular*}{\linewidth}{@{\extracolsep{\fill}}lcccc@{}}
\toprule
\textbf{Agent} & \textbf{Passing} & \textbf{A3}$\downarrow$ & \textbf{DTW}$\downarrow$ & \textbf{$\Sopt$}$\uparrow$ \\
\midrule
\csname @@input\endcsname sections/rq1_step50_rows.tex
\bottomrule
\end{tabular*}
\caption{Passing traces and mean A3, DTW and $\Sopt$ per agent at the 50-step budget, with 95\% bootstrap intervals~\cite{efron1993bootstrap} in brackets. Each agent is scored against references rebuilt without its own traces (LOAO, Section~\ref{sec:rq-setup}) and averaged over the admitted tasks it passes. UI-TARS-1.5-7B appears twice because two runs were released. Bold marks the best value in each column.}
\label{tab:rq9-step50}
\end{table*}

Table~\ref{tab:rq9-step50} shows that the process metrics separate the agents on the tasks they pass. Mean distance from ideal varies threefold across agents but largely tracks step count (RQ4), whereas DTW varies about twofold, from \loaoBestDtw{} for \loaoBestDtwAgent{} to \loaoWorstDtw{} for \loaoWorstDtwAgent{}. The intervals of adjacent agents overlap, so DTW separates groups of agents rather than a strict order. AGI-0, AutoGLM-V and AutoGLM form a bottom group whose intervals lie above those of every other agent, while the two Claude agents have the lowest means but overlap the middle group. Scoring against the full references instead, so that agents are compared partly against their own runs, gives a ranking that agrees with LOAO at Spearman \loaoRhoFifty{} (\loaoRhoFifteen{} at \stepBucket{} steps, Appendix~\ref{sec:eval-rq7}). The A3 ranking of the agents is stable across the two budgets (Spearman $\rho=\rqNineSpearman$, Appendix~\ref{sec:eval-rq9}). Under in-sample scoring, pairwise win rates over \fuTaskPairs{} within-task agent pairs and task fixed effects reproduce the per-agent DTW ordering (Spearman \fuWinRateRhoDtw{} and \fuFERhoDtw{}), so it does not come from agents passing different tasks.

Because distance from ideal largely tracks step count we test whether the separation survives once trace length is removed. Within each task we regress each per-trace metric on log trace length and ask whether agents still differ in the residual. For DTW most of the between-agent variance survives (in-sample, $\eta^2$ falls only from \lcEtaRawDtw{} to \lcEtaResDtw{}) and agents still differ under LOAO (Kruskal--Wallis $p<\loaoKwPFifty$ at 50 steps and $p=\loaoKwPFifteen$ at \stepBucket{} steps). For $\Sopt$ most of it does not as $\eta^2$ falls from \lcEtaRawSopt{} to \lcEtaResSopt{}, and across agents mean distance from ideal tracks mean trace length at Spearman \lcAgentRhoLenAThree{}. The length-independent separation of agents therefore comes from route conformance (DTW), which measures distance from the reference routes, whereas $\Sopt$ mostly reflects how economically an agent reaches the goal, the reading we adopt in RQ4.

\subsection{RQ2: Agreement with Human Judgment}
\label{sec:rq-human}

A pilot with two of the authors as annotators compared \rqSixNItems{} pairs of co-passing \stepBucket-step trajectories chosen to span $\Sopt$ gaps from near-ties to clear differences (Appendix~\ref{sec:eval-rq6}). Both annotators preferred the higher-$\Sopt$ trajectory on most pairs where they did not call a tie (Kendall $\tau=\rqSixTauSopt$ and \rqSixTauSoptTwo{} with the signed $\Sopt$ gap), but raw step count predicted their choices about as well ($\tau=\rqSixTauSteps$ and \rqSixTauStepsTwo{}). The pilot therefore could not separate $\Sopt$ from a preference for shorter trajectories, and the choices were nearly uncorrelated with the DTW gap ($\tau=\pilotTauDtwOne$ and \pilotTauDtwTwo{}).

We therefore ran a second study that holds length fixed. Two annotators who are not authors, graduate researchers who volunteered, compared \elN{} pairs of passing trajectories of exactly equal length from the same task, \elNFifteen{} at \stepBucket{} steps and \elNFifty{} at 50 steps. Both trajectories of a pair belong to the consensus set and their LOAO DTW differs by at least 0.05. On \elNTied{} of the pairs $\Sopt$ is also tied, so neither step count nor economy can explain a preference there. The interface, rubric and question are those of the pilot. Each trajectory appears as a grid of screenshots with the action taken at each step, agent identities and metric values are hidden, the order is randomized, and the annotator judges on a five-point scale which trajectory completed the task more cleanly.

The two annotators agree on the direction of their judgment on \elSignAgree{} of \elN{} pairs (\elSignAgreePct{}), mostly because both call \elMutualTies{} pairs equally clean, which also depresses the quadratic-weighted Cohen's $\kappa$ to \elKappa{}. They chose opposite trajectories on only \elOpposite{} pairs. On the \elNTied{} $\Sopt$-tied pairs the mean judgment is decisive on \elTiedDecisive{} and favors the lower-DTW trajectory on \elTiedAgree{} of them (sign test $p=\elTiedP$, Kendall $\tau=\elTiedTau$), and on runs of five or more steps the result is the same (\elTiedLongAgree{} of \elTiedLongDecisive{}). In-sample DTW (\elPaperAgree{} of \elTiedDecisive{}) and DTW against the best-matching reference route (\elBestAgree{} of \elTiedDecisive{}) do no better. Over all \elN{} pairs the lower-DTW trajectory wins \elAllAgree{} of the \elAllDecisive{} decisive pairs ($p=\elAllP$). People who compare two equally long passing runs mostly judge them equally clean, and when they do not, their choice does not follow DTW. Conformance therefore captures how a run departs from the reference routes rather than the cleanliness a person sees in a screenshot grid, and Section~\ref{sec:rq-views} shows what such departures reveal.

OSWorld-Human~\cite{osworldhuman} annotates a minimal human trajectory for every OSWorld task. Without any annotation the shortest path through \toolname{}'s merged graph matches this human step count within one step on \smHumanWithinOne{} of tasks (Appendix~\ref{app:osworld-human}).

\subsection{RQ3: Grounding in the Benchmark Checker}
\label{sec:rq-ground}

Because the checker only selects the traces merged into the reference we test the reference's own decision on the \hoSeqN{} traces at \stepBucket{} steps that lie outside its merge set. The dominator tree passes a trace when the trace reaches in order every milestone on a path of the tree from the initial state to a final state. We compare this decision with two kinds of baseline. Final-state baselines read only the last screen and either pass it with the instruction to an LLM judge or match it against the consensus passers' final screens. A trajectory LLM judge instead reads the instruction, the actions and up to eight screenshots of the whole run. Sequence baselines compare a trace's serialized actions with the consensus traces under edit distance, BLEU, or ROUGE-L at the threshold that maximizes each one's own $F_1$ on the evaluation traces.

\begin{table}[t]
\centering
\small
\setlength{\tabcolsep}{4pt}
\begin{tabular*}{\linewidth}{@{\extracolsep{\fill}}lcccc@{}}
\toprule
\textbf{Method} & \textbf{Acc.} & \textbf{Prec.} & \textbf{Rec.} & \textbf{$F_1$} \\
\midrule
Final-screen judge$^{\dagger}$ & \hoLlmSharedAcc{}          & \hoLlmSharedPrec{}          & \hoLlmSharedRec{}          & \hoLlmSharedFOne{} \\
Trajectory judge$^{\dagger}$ & \hoTrajSharedAcc{} & \hoTrajSharedPrec{} & \textbf{\hoTrajSharedRec{}} & \hoTrajSharedFOne{} \\
Reference screenshot$^{\dagger}$ & \textbf{\hoRefSharedAcc{}} & \textbf{\hoRefSharedPrec{}} & \hoRefSharedRec{}          & \hoRefSharedFOne{} \\
\toolname{}$^{\dagger}$ & \textbf{\hoDomSharedAcc{}} & \hoDomSharedPrec{}          & \textbf{\hoDomSharedRec{}} & \textbf{\hoDomSharedFOne{}} \\
\midrule
Edit distance$^{\ddagger}$ & \hoLevAcc{}                & \hoLevPrec{}                & \hoLevRec{}                & \hoLevFOne{} \\
BLEU$^{\ddagger}$ & \hoBleuAcc{}               & \hoBleuPrec{}               & \hoBleuRec{}               & \hoBleuFOne{} \\
ROUGE-L$^{\ddagger}$ & \hoRougeAcc{}              & \hoRougePrec{}              & \textbf{\hoRougeRec{}}     & \hoRougeFOne{} \\
\toolname{}$^{\ddagger}$ & \textbf{\hoDomSeqAcc{}}    & \textbf{\hoDomSeqPrec{}}    & \hoDomSeqRec{}             & \textbf{\hoDomSeqFOne{}} \\
\bottomrule
\end{tabular*}
\caption{Agreement of each method's pass decision with the \osworldv{} checker at \stepBucket{} steps on traces outside the reference's merge set. Rows marked $\dagger$ use the \hoSharedN{} traces from \blnSharedTasks{} tasks that the final-state baselines cover and rows marked $\ddagger$ all \hoSeqN{} traces from \nTasks{} tasks. The sequence baselines use their best-$F_1$ threshold, and \toolname{} passes a trace that reaches in order every milestone on a dominator-tree path to a final state. Bold marks the best value in each block.}
\label{tab:rq3-outcome-baselines}
\end{table}

Table~\ref{tab:rq3-outcome-baselines} shows that the dominator decision matches the reference-screenshot baseline in accuracy with no difference under a McNemar test~\cite{mcnemar1947note} on paired predictions ($p=\hoMcnemarP$). It exceeds that baseline, both LLM judges, and every sequence baseline in $F_1$ but by margins within the bootstrap intervals (\fuFOneDiffFinal{}, 95\% CI \fuFOneDiffFinalCI{} against the reference screenshot, \fuFOneDiffSeq{} \fuFOneDiffSeqCI{} against ROUGE-L), so we read it as parity. The two decisions reach the same accuracy through different errors. They disagree on \cpDisagree{} of the \cpN{} traces and each is right on \cpDomRight{} of them, and passing a trace only when both accept it raises precision from \cpDomPrec{} to \cpBothPrec{} and accuracy to \cpBothAcc{}. The trajectory judge reaches \hoTrajSharedFOne{} $F_1$ and does not differ significantly from the dominator decision (McNemar $p=\hoTrajSharedMcNemarP$). Among passing traces the sequence baselines' similarity correlates only weakly with $\Sopt$ (Spearman \seqLevSoptRho{} for edit distance) because a run that reaches the same milestones through different keystrokes looks distant under token similarity. Disagreements with the checker cluster on tasks whose success depends on state a screenshot cannot show, such as a browser profile file (Appendix~\ref{app:rq2}). The reference also accepts \holdoutPosCovFifty{} of the held-out passing traces at 50 steps and \holdoutPosCovFifteen{} at \stepBucket{} steps and thus most passing runs it never saw. On 100 sampled decisions the LLM equivalence judge underlying the reference agrees with two annotators on \judgeAgreeOne{} and \judgeAgreeTwo{} of pairs (Cohen's $\kappa=\judgeKappaOne$ and \judgeKappaTwo, Appendix~\ref{app:judge}). Most of its errors split screens the annotators consider the same, which makes the reference finer rather than merging distinct states. Agreement with the checker shows that the reference is grounded in the benchmark's notion of success and the process metrics build on this grounding. At parity on the pass decision the same reference also reports what the final-screen and sequence baselines cannot, namely the milestone at which a rejected run stopped (Section~\ref{sec:rq-fail}) and how cleanly a passing run reached the goal (Section~\ref{sec:rq-separate}).

Two graph-free baselines use the same screenshots and agreeing traces. Peer-min scores each passing trace by its DTW to the nearest agreeing trace and peer-mean by its mean DTW over the agreeing traces, both without the evaluated agent's traces. At 50 steps peer-mean ranks the agents much like the graph DTW (Spearman \peerMeanRho{}) and peer-min less so (\peerMinRho{}), and both correlate more with trace length than the graph DTW (pooled Pearson $r=\peerMinLen$ and \peerMeanLen{} against \loaoDtwLenPooled{}). What the merged graph adds is a single reference that can be inspected, with merged states, shared routes and milestones where they exist, in place of several unaligned traces. It lets an analyst locate the steps at which a run left the reference routes (Section~\ref{sec:rq-views}) and supports the milestone diagnosis of failing runs (Section~\ref{sec:rq-fail}).

\subsection{RQ4: Two Measures of Optimality}
\label{sec:rq-views}

The economy score $\Sopt$ and DTW order the agents differently in Table~\ref{tab:rq9-step50}. We correlate each measure with trace length over all 50-step passing traces to see why. Raw distance from ideal correlates with trace length at Pearson $r=\corrAThreeTraceLen$, as expected for a count of excess states. Normalizing it into $\Sopt$ removes about half of that dependence ($R^2\approx\rsqSoptTraceLen$). The agent order barely changes, as mean $\Sopt$ ranks the agents at Spearman \soptAgentRhoLen{} against mean trace length. Pooled over traces, DTW is unrelated both to trace length ($r=\corrDtwTraceLen$ in-sample and \loaoDtwLenPooled{} under LOAO) and to raw distance from ideal ($r=\corrDtwAThree$). The pattern is the same at \stepBucket{} steps (Appendix~\ref{sec:eval-rq11}).

An agent scores well on distance from ideal and poorly on DTW when it finishes in few states along a route the other passers did not take. Such routes occur throughout OSWorld. On \layerTwoAgentCovZeroN{} of the \nLayerTwo{} tasks that we align with OSWorld-Human a passing agent bypasses the human workflow with terminal commands, scripts or other shortcuts (Appendix~\ref{app:osworld-human}). On these \scN{} tasks the passing agent's DTW is about twice that on the other \scOtherN{} tasks with a DTW score (median \scDtw{} against \scDtwOther{}, one-sided Mann--Whitney $p=\scDtwP$) although its trace is shorter (\scLen{} against \scLenOther{} states) and its A3 lower (\scAThree{} against \scAThreeOther{}). DTW therefore flags a shortcut that a step count rewards.

\begin{figure*}[t]
  \centering
  \includegraphics[width=\textwidth]{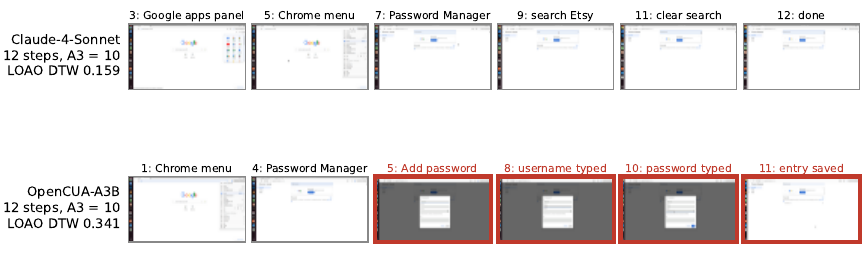}
  \caption{Two passing runs of \texttt{chrome/12086550}, which asks the agent to check the saved Etsy login without revealing it, at a 15-step budget (six of twelve screenshots each). Both pass the checker in 12 steps with A3 $=10$. OpenCUA-A3B also saves a password entry the user never asked for (red frames), and its LOAO DTW is \caseDtwOpencua{} against \caseDtwClaudeFour{} for Claude-4-Sonnet.}
  \label{fig:case-password}
\end{figure*}

Runs of equal length show what conformance adds (Figure~\ref{fig:case-password}). On task \texttt{chrome/12086550}, which asks the agent to open the browser's password storage and check the Etsy login without revealing it, Claude-4-Sonnet and OpenCUA-A3B both pass in 12 steps, both belong to the consensus set, and both have A3 $=10$. Step count and $\Sopt$ therefore tie them. Claude-4-Sonnet briefly opens and closes the Google apps panel, opens Chrome's password manager, searches for Etsy and clears the search. OpenCUA-A3B reaches the password manager and then adds and saves a new entry for \texttt{example.com} with the username ``etsy.com'' and the password ``thistestpassword!''. Its LOAO DTW is \caseDtwOpencua{} against \caseDtwClaudeFour{} for Claude-4-Sonnet, driven mainly by these extra steps. Neither the checker nor the step count nor $\Sopt$ catches the unrequested credential.

We therefore read $\Sopt$ as the economy of a trajectory and DTW as its conformance to the reference routes and report both. $\Sopt$ is in effect a step count made comparable across tasks, and what \toolname{} adds to it is the ideal path it is normalized by, which is learned from passing traces without annotation. DTW provides what a step count cannot, a pointer to the runs and steps that left the routes other agents took, which an analyst then inspects.

\subsection{RQ5: Diagnosing Failing Runs}
\label{sec:rq-fail}

A failing run scores zero under the binary result whether it stalled at the first screen or one step from the goal. \metricProg{} separates these cases by recording how far into the milestone sequence the run got and which milestone stopped it. Appendix~\ref{sec:eval-rq4} walks through one task on which seven failing agents stop at three different milestones. Of the \nFailSplit{} failing traces at \stepBucket{} steps \fracFailStart{} never get past the initial state and \fracFailPartway{} stop partway through the milestone sequence. The remaining \fracFailAll{} reach every milestone yet fail the checker. The split differs across agent families (Appendix~\ref{sec:eval-rq4}). At 50 steps on the \failFiftyTasks{} tasks with an intermediate milestone \failFiftyStart{} of the \failFiftyN{} failing traces never get past the initial state, \failFiftyPartway{} stop partway and only \failFiftyAll{} reach every milestone. Most 50-step failures are therefore stalls that the reference localizes.

Strict dominators keep an intermediate milestone on \interMilestoneFifteen{} of \nTasks{} tasks at \stepBucket{} steps and \interMilestoneFifty{} of \nTasksFifty{} at 50 steps. On the other tasks the agreeing passers reach the goal by different routes and share no intermediate screen, and a strict dominator declines to invent one. Relaxing dominance to \emph{soft milestones}, states that at least half of the reference agents visit, yields intermediate checkpoints on \softFifteen{} of \nTasks{} and \softFifty{} of \nTasksFifty{} tasks, and the released implementation reports both.

\subsection{RQ6: Effect of Task Conditioning}
\label{sec:rq-ablation}

We ablate task conditioning by replacing the per-task criteria with one generic prompt that asks whether two screens are functionally identical. Without task conditioning terminal calibration splits the final states so finely that \ablDropped{} of \ablTotal{} tasks no longer reach enough agreeing traces and drop out. On the remaining \ablAdmitted{} tasks the generic criteria keep cosmetically different screens apart and the dominator tree fills with extra milestones. It grows from \ablTCVDmean{} to \ablGenVDmean{} milestones on average and from \ablExTCVD{} to \ablExGenVD{} on one Chrome task. Task conditioning therefore keeps the reference compact (Appendix~\ref{sec:eval-rq5}).

Appendix~\ref{app:results} reports further robustness checks.

\section{Related Work}
\label{sec:related}

Computer-use and web-agent benchmarks such as OSWorld~\cite{xie2024osworld} and WebArena~\cite{zhou2024webarena} grade an agent by checking the environment's terminal state against a task-specific predicate (Appendix~\ref{app:related}).

A recent line of work grades the trajectory of an agent rather than only its outcome. Some methods keep a person in the loop for the reference. WebCanvas~\cite{webcanvas} annotates the key nodes that any valid solution of a web task must pass through while OSWorld-Human~\cite{osworldhuman} records an optimal human trajectory for each task and measures how many extra steps an agent takes. AgentBoard~\cite{ma2024agentboard} annotates the subgoals of each task to report a progress rate, AgentQuest~\cite{gioacchini2024agentquest} reports progress and repetition rates against annotated milestones, TheAgentCompany~\cite{xu2024theagentcompany} awards partial credit at hand-written checkpoints, and Android Agent Arena~\cite{chai2025a3} checks mobile agents against hand-specified essential states. Other methods use an LLM or a second agent as the judge. WebVoyager~\cite{he2024webvoyager} and WebJudge~\cite{mind2webonline} judge web-agent trajectories with a multimodal LLM and \citet{pan2024autonomous} use such an evaluator to refine digital agents. Agent-as-a-Judge~\cite{agentasjudge} scores intermediate steps with a second agent and the AgentRewardBench benchmark~\cite{agentrewardbench} measures how reliably an LLM judge agrees with human verdicts on web trajectories. OSWorld 2.0~\cite{osworld2} also moves past pass-or-fail by reporting a partial score beside its binary completion metric. \toolname{} shares the goal of scoring process but its reference is not hand-annotated per task, and an LLM never grades the trajectory. Its milestones are the dominators of a state machine induced from a few passing traces and at scoring time the LLM judge only decides whether two screens show the same state.

A second line of work checks runtime behavior against a structural reference through record-and-replay oracles~\cite{memon2016recordreplay}, model-based testing~\cite{utting2007practicalMBT}, automata learning~\cite{angluin1987learning}, or the dominator analysis of compilers~\cite[see also Appendix~\ref{app:related}]{lengauer1979fast}. These methods need a hand-written specification, source-level access, or an exact replay match whereas \toolname{} infers its reference from passing traces alone. Closest in spirit are process mining, which learns a model from event logs and checks new runs against it~\cite{vanderaalst2016process,rozinat2008conformance}, and state-merging inference such as k-tails, RPNI and EDSM~\cite{biermann1972ktails,oncina1992rpni,lang1998edsm}. Both assume discrete event labels, whereas \toolname{} must first decide which screenshots show the same state.

A third line of work uses learned models to grade agent output. LLM-as-a-judge approaches such as MT-Bench and Chatbot Arena~\cite{zheng2023judging} prompt a strong LLM to compare candidate outputs against a reference answer or rubric. AgentDiagnose~\cite{ou2025agentdiagnose} measures trajectory qualities such as backtracking and self-verification and validates them against human annotations. AgentRx~\cite{barke2026agentrx} diagnoses agent failures from execution trajectories. Process-supervision approaches~\cite{uesato2022solving,lightman2024lets} train reward models on per-step labels so that intermediate reasoning is scored along with the final answer. \toolname{} derives its process signal from the structure of unlabeled passing traces rather than from an LLM judgment of the final state or from expensive per-step human labels.

\section{Conclusion}
\label{sec:conclusion}

Sequential-agent benchmarks score the outcome of a task but not the trajectory that produced it and so hide much of the behavior that distinguishes one agent from another. \toolname{} learns a per-task reference state machine and dominator tree from three or more passing traces and scores any candidate trace by its economy, its conformance to the reference routes, and its progress along the milestones. On \osworldv{} the metrics separate agents that the binary result ties and identify where failing agents stop. Conformance separates agents even when each is scored against a reference built without its own runs. The procedure needs only passing traces and a task instruction, inputs that other agent benchmarks also provide (Appendix~\ref{sec:cross-env}).

\section*{Limitations}
\label{sec:limitations}

The reference depends on how many passing traces it is built from and on how diverse they are. Traces that follow one strategy yield a narrow reference, and traces that follow disjoint strategies share fewer milestones. \toolname{} admits a task with as few as three agreeing passing traces to show that a small number of passing runs already yields useful process metrics. More traces per task would give a richer reference, but a higher threshold also removes tasks, and at \stepBucket{} steps it would leave too few tasks for the evaluation to support firm conclusions. Rebuilding ten references with three to ten traces shows that the effect of adding traces is task-specific (Appendix~\ref{sec:eval-rq7}). The threshold also biases the evaluation toward tasks within the current frontier of agent capability and underrepresents harder tasks where the reference could still support partial-credit reporting. References merged from few traces tend to have larger dominator trees (correlation \corrDomSizeConsFifteen{} between dominator-tree size and consensus-set size at 15 steps), and the per-task confidence score of Appendix~\ref{sec:eval-stats} flags such references. Future work can choose the number of traces per task from this confidence score and build strategy-specific references by clustering passing traces that take disjoint routes (Appendix~\ref{app:stats}).

The node-counted metrics are sensitive to step count. A3 and the C-family step counts grow with the number of recorded screenshots per UI action so an agent that logs at a finer cadence is penalized relative to one that logs sparsely even when both follow the same dominator sequence. \toolname{} mitigates the effect by normalizing A3 against the per-task ideal-path length and by reporting C as the share of trace steps that are optional but some sensitivity remains. We therefore also report the dynamic-time-warping cost of aligning a trajectory to the consensus path under a perceptual state distance because by construction it does not grow with logging cadence. DTW captures one aspect of a trajectory. On passing runs of equal length people mostly see no difference in cleanliness and do not prefer the run with the lower DTW (Section~\ref{sec:rq-human}), and DTW charges a valid shortcut, an unrequested side effect and a cosmetic layout change alike. Within a task it also decreases slightly with trace length. Our human studies are small, with two annotators each, and we leave a larger study of what people consider a clean trajectory to future work.

The equivalence judge is imperfect. Its errors mostly split screens that annotators consider the same (Appendix~\ref{app:judge}). A split can remove a milestone that the passers share and can push a passing run out of the consensus set. Consensus sets are the largest connected component of pairwise terminal judgments, so they need not be pairwise equivalent. On average \consDensityFifteen{} of the pairs in a consensus set are judged equivalent at \stepBucket{} steps and \consDensityFifty{} at 50 steps, and restricting references to a maximum clique leaves the agent ranking largely unchanged (Appendix~\ref{sec:eval-rq7}).

Leave-one-agent-out scoring removes an agent's own screenshots, nodes and edges from the reference but keeps the merge decisions, consensus sets and task admission of the full reference, which the agent's traces helped form. Rebuilding these steps for each agent as well is left to future work.

The semantic equivalence tier of the merger calls a multimodal LLM. The visual tier settles near-identical pairs without an LLM call but the cost of the semantic tier still scales with the number of borderline pairs and dominates on tasks with high visual variance. The LLM-free sequence baselines of Section~\ref{sec:rq-ground} (edit distance, BLEU, and ROUGE-L) show what a reference without LLM-based equivalence achieves although they also differ from \toolname{} in how they represent a trace.

The evaluation covers step budgets of \stepBucket{} and 50. The \stepBucket-step bucket admits trajectories with relatively short ideal paths and may understate the differentiation that process metrics provide on longer-horizon tasks. At 50 steps the failing-trace metrics are computed on the \failFiftyTasks{} tasks whose reference keeps an intermediate milestone. Failure localization is coarse on the remaining tasks, whose strict dominator tree keeps only the initial and final states. Budgets beyond 50 steps remain future work.

The evaluation is also single-environment. The framework takes only a set of passing traces and a per-task instruction and has no OSWorld-specific dependency in the reference-construction pipeline or the metric definitions. Generalizing to other computer-use and web-agent benchmarks~\cite{zhou2024webarena} therefore requires only their trace stream and instructions rather than a redesign of the framework. Cross-environment results within the computer-use agent family are the most important follow-up.

The reference observations are screenshots and dominator nodes are equivalence classes of screenshots. Tasks whose success depends on non-visual state such as file contents or database records can produce traces that visually match a successful run yet fail the \osworldv{} checker. The false positives analyzed in Appendix~\ref{app:rq2} concentrate on this case. We leave augmenting the state representation with accessibility-tree dumps or DOM snapshots to future work.

Each task holds out a single positive trace. The holdout is reproducible by construction but its statistical weight is small. Aggregated over all per-task folds the reference accepts \holdoutPosCovFifty{} of held-out positives at 50 steps (Appendix~\ref{sec:eval-rq7}). A $k$-fold consensus check or a split that merges only the minimum number of traces and holds out the rest would tighten the per-task evidence that the reference is not overfit to its merge set.

\section*{Ethical Considerations}
\label{sec:ethics}
The traces we analyze come from publicly released \osworldv{} run archives of agents operating in virtual machines on synthetic tasks. We collected no data from people beyond the annotations of our human evaluations. The two annotators of the pilot study and of the equivalence-judge validation are authors of this paper. The two annotators of the equal-length study are graduate researchers who are not authors and who volunteered. They annotated only screenshots of agents operating virtual machines on synthetic tasks, and we collected no personal information about them. All annotators worked through web pages that hid agent identities, metric values, and the judge's verdicts. \toolname{} uses an LLM to judge whether two screenshots show equivalent states and the evaluation reports how conditioning that judgment on the task changes the reference. A metric that rewards conformance to the consensus path could penalize a valid strategy that no earlier agent took. We therefore report the conformance measure beside the length-based measure rather than as a single score and do not recommend training an agent to maximize either measure alone.

\bibliography{custom}

\appendix

\section{Reference Construction Details}
\label{app:construction}
This appendix gives the construction stages that Section~\ref{sec:ground-truth} summarizes.

The reference for a task is constructed automatically from its passing
traces without hand-written assertions or task-specific oracles. Its stages are prefix-tree aggregation, state equivalence, consensus selection with a held-out check, and dominator extraction. Each
stage produces an artifact that the metrics in Section~\ref{sec:metrics} read.

\subsection{State Equivalence Details}
\label{app:equiv}
The semantic tier is task-conditioned. \toolname{} first resolves a
per-task criteria string by passing the task instruction to the LLM with a meta-prompt
that asks which screen differences are task-relevant and which are cosmetic.  The same two screenshots can be judged equivalent for one task and
inequivalent for another. For example, an open file dialog is
irrelevant to a spreadsheet edit but pivotal to a save-as task.

Dynamic
UI elements unrelated to task progress such as blinking text cursors and animated
loading spinners fall in the borderline
band by design. The visual thresholds are tuned conservatively so that small pixel-level
changes from such sources escalate to the semantic tier rather than silently merging or
splitting states. The task-conditioned criteria there mark them as cosmetic. The
resolved criteria string is then injected into every semantic-diff prompt for that task
and cached process-wide so the judge sees the task description and the comparison
standard together.

\subsection{Validation of the Equivalence Judge}
\label{app:judge}
Because the reference rests on the LLM equivalence judge we checked the judge against human annotators. We sampled 100 of its cached decisions balanced between its two verdicts. Two annotators labeled each screenshot pair as the same or a different state using the task criteria the judge saw. The judge agrees with the annotators on \judgeAgreeOne{} and \judgeAgreeTwo{} of pairs (Cohen's $\kappa=\judgeKappaOne$ and \judgeKappaTwo) and the annotators agree with each other at $\kappa=\judgeHumanKappa$ (\judgeHumanAgree{} of \judgeN{} pairs). On the \judgeHumanAgree{} pairs where the annotators agree the judge matches their label on \judgeConsRight{} (\judgeConsPct{}). The judge is reliable when it merges and unreliable when it splits. Of these pairs the annotators call \judgeSameRight{} of the \judgeSameN{} it merged the same state but only \judgeDiffRight{} of the \judgeDiffN{} it split different states. The judge therefore over-splits. This makes the reference finer and can charge an agent for a detour a person would not count, but it rarely merges distinct states. Because the sample is balanced between the two verdicts these rates are not agreement on the judge's natural mix of decisions. Over-splitting also affects consensus. A consensus set is the largest connected component of the pairwise terminal judgments, so two of its traces need not be judged equivalent to each other. On average \consDensityFifteen{} of the pairs in a consensus set are judged equivalent at \stepBucket{} steps and \consDensityFifty{} at 50 steps, and \consNotCompleteFifty{} of the \nTasksFifty{} consensus sets at 50 steps are not fully connected. Appendix~\ref{sec:eval-rq7} shows that restricting references to a maximum clique leaves the agent ranking largely unchanged.

\subsection{Terminal Calibration}

Even under task-aware criteria the terminal states of passing traces from different
agents can disagree on whether the task is complete. One agent may leave a confirmation
toast on screen while another dismisses it before stopping and a third closes the
application. Merging across such terminals would inject spurious states into the
reference. \toolname{} therefore runs a two-pass terminal calibration before any merge.

The first pass compares every pair of candidate terminal states under the initial
criteria and records the mismatches together with the LLM's stated reasons. The
criteria-refinement step turns this mismatch feedback into a single
revised criteria string. The second pass repeats the pairwise comparison under the
refined criteria. The resulting equivalence relation defines an undirected graph
over the candidate passing traces. \toolname{} takes the largest connected component of this graph
as the consensus terminal class and drops every trace outside the component from the
merge. Non-consensus traces are not discarded silently. They are recorded in the
per-task calibration log so a later audit can reconstruct why a trace was excluded.

\subsection{Holdout and Merge Threshold}

A reference learned from passing traces risks circularity. A metric that rewards a
trace for resembling a reference it helped build measures nothing. \toolname{} therefore splits the
consensus set into a reference-construction set and a held-out positive set. \toolname{} merges $N{-}1$ of the $N$
consensus passing traces of a task into the reference and sets aside $1$, chosen by a fixed deterministic rule (the last agent in alphabetical order). The held-out trace is later scored against the reference along with every
other trace in the evaluation pool. A passing score on it confirms
that the reference accepts unseen positives rather than only its own merge inputs. Section~\ref{sec:rq-ground} also scores every other unmerged trace including passing traces outside the consensus class and all failing traces. An alternative split that merges only the minimum number of traces and holds out all the rest would give each task several held-out positives. It trades reference quality for holdout size because references merged from few traces inflate the dominator tree (Appendix~\ref{sec:eval-rq10}).

The minimum merge size, \texttt{min\_gt\_merge\_traces}, is set to $2$. With one
held-out trace a task is admitted to evaluation only when at least three consensus
passing traces are available. Tasks that fall short are excluded from the evaluation. The reference is therefore never built from a single passer.

\subsection{Dominator Extraction Details}
Loading screens that appear in only some traces do not dominate because alternative
paths skip them. Optional dialogs invoked by one agent and bypassed by another do not
dominate either. The dominator subtree therefore keeps the milestone sequence that the passing traces agree on.
The dominator-tree metrics of
Section~\ref{sec:metrics} read this subtree and use it to grant a failing
trace partial credit.

\subsection{Full Procedure}
Algorithm~\ref{alg:reference} composes these stages into a single deterministic
procedure. The procedure returns $\bot$ for tasks that fail the minimum-consensus
threshold. Those tasks are excluded from the evaluation of
Section~\ref{sec:eval}.

\begin{algorithm}[t]
\caption{Construct Reference Model for One Task.}
\label{alg:reference}
\begin{algorithmic}[1]
\Require Passing traces $\mathcal{T}=\{T_1,\ldots,T_n\}$; task instruction $\tau$;
         minimum merge size $k$ (default $2$).
\Ensure Merged state machine $G$, dominator subtree $D$, holdout trace $T_h$;
        or $\bot$ if the task lacks consensus.
\State $\Pi \gets \{\textsc{ConstructPTA}(T_i) : T_i \in \mathcal{T}\}$
\State $C \gets \textsc{ResolveCriteria}(\tau)$
        \Comment{task-conditioned equivalence prompt}
\State $E \gets \textsc{PairwiseTerminalEq}(\Pi, C)$
\State $M \gets \textsc{MismatchReasons}(E)$
\State $C' \gets \textsc{RefineCriteria}(C, M)$
\State $E' \gets \textsc{PairwiseTerminalEq}(\Pi, C')$
\State $S \gets $ largest connected component of $(\Pi, E')$
\If{$|S| < k + 1$}
  \State \Return $\bot$
\EndIf
\State $T_h \gets$ one trace from $S$, the rest go to merge
       \Comment{train/test split: $|S|{-}1$ for reference, $1$ held out}
\State $G \gets \textsc{MergePTAs}(S \setminus \{T_h\},\, C')$
       \Comment{visual tier first, LLM on borderline pairs}
\State $\mathit{idom} \gets \textsc{Dominators}(G,\, s_0)$
\State $D \gets$ subtree of $\mathit{idom}$ spanning $s_0$ to the terminal class of $G$
\State \Return $(G, D, T_h)$
\end{algorithmic}
\end{algorithm}

\section{Metric Definitions}
\label{app:metrics}
This appendix gives the raw counts behind the component scores of Section~\ref{sec:metrics}.

\paragraph{Overview of the families.} On passing
traces \emph{\metricOpt} measures how economically a successful run reaches the goal and how closely it follows the
reference routes, and \emph{\metricPars} measures how free of optional detours
and loops that run is. On failing traces \emph{\metricProg} measures how deep
into the mandatory milestone sequence the agent reached, and its diagnostic counts record where it stopped and how many states it tried. The implementation also records the coverage of a failing trace (\texttt{B1\_coverage\_percent}), which is computed exactly like milestone progress, so we report one score.

\paragraph{Excursions and revisits.} This paragraph defines two of the three \metricOpt{} counts and names each for what it measures so that a result can be read aloud without a
letter-number code. \emph{Excursions}
(\texttt{A1\_extra\_states\_outside\_sm}) count the trace
states that match no state of the reference they are scored against under the same equivalence used during
construction. In our implementation that reference is the dominator subtree, the same graph whose shortest path defines the ideal trajectory of A3, so an excursion is a trace state that matches no milestone. \emph{Revisits} (\texttt{A2\_cycles\_not\_in\_dom\_tree})
count the points where the trace returns to an earlier state without
that revisit appearing as a dominator-level backtrack. The companion denominator
\texttt{A2\_cycles\_total} accompanies revisits so that a long trace with many legitimate
cycles is not penalized as harshly as a short trace with the same raw count.

\paragraph{Milestone spacing and backtracking.} The count \texttt{C1\_steps\_between\_dom\_nodes\_sum} sums the number of trace steps
between consecutive milestone matches. \texttt{C1\_steps\_between\_dom\_nodes\_avg}
reports the per-segment average and \texttt{C1\_segments} the number of inter-milestone
segments measured. The count \texttt{C2\_backtrack\_to\_cleared\_dom\_count} reports how
often the trace returns to a milestone it had already cleared. Such returns signal confusion
about progress.

\paragraph{Comparability across logging policies.} An agent that records two
screenshots per UI action inflates A3 relative to one that records a single screenshot
even on an identical trajectory. A3 in \metricOpt{} and the step counts in \metricPars{} are computed over trace
and reference nodes. \toolname{} reduces this sensitivity by normalizing A3 against the ideal-path length and reporting \metricPars{} as a ratio, and it reports the step-invariant DTW alongside A3. The
Limitations section discusses the residual sensitivity.

\paragraph{DTW state distance.} The perceptual state distance used by DTW is piecewise. It is $d = 0$ when the perceptual-hash distance is at most $8$ and SSIM
is at least $0.92$. Otherwise $d = 1 - \mathrm{SSIM}$.

\paragraph{Reading the component scores.} Higher D1 means more of the task was completed before the trace went off-rails. A trace
that never leaves the initial state receives credit only for that state while a trace that reached the final
milestone but failed the \osworldv{} success check scores $1$. Higher $\Spars$ means the trace spent a larger share of its steps on mandatory
milestones rather than on optional structure. A trace that walks the milestone sequence
with no detours scores $\Spars = 1$ while a trace where most steps are optional scores
close to $0$.

\paragraph{Exploration volume.} The diagnostic count
\texttt{B2\_total\_states\_tried} records the size of the failing trace itself as a
measure of exploration volume. A trace that gives up after one click and a trace that
explores ten dead ends both fail but B2 separates them.

\paragraph{Bottleneck identifiers.} Milestone progress is equivalent in spirit to
\texttt{D2\_last\_matched\_dom\_index} divided by the total milestone count. The field
\texttt{D2\_bottleneck\_dom\_node\_id} identifies the first unreached milestone, and
\texttt{D2\_bottleneck\_note} records whether the bottleneck is a specific milestone or
the end of the dominator sequence.

\section{Experimental Setup}
\label{app:setup}

\label{sec:eval-setup}

The dataset comes from publicly released \osworldv{} run archives at a short \stepBucket-step budget where enough agents had complete traces and at a longer 50-step budget (Appendix~\ref{sec:eval-rq9}). The consensus and holdout rules of Section~\ref{sec:ground-truth} admit \nTasks{} tasks of the ten-domain OSWorld benchmark at the \stepBucket-step budget and \nTasksFifty{} at the 50-step budget. The \stepBucket-step tasks break down into 21 Chrome tasks, 2 GIMP tasks, and 4 LibreOffice Writer tasks across \nAppsFifteen{} of the ten OSWorld application domains. Table~\ref{tab:per-app} breaks the metrics down by application.

The concentration in a few applications reflects the admission funnel at a short budget. At \stepBucket{} steps most OSWorld tasks outside the easiest Chrome and document-editing flows do not accumulate enough independent passing runs to calibrate a terminal state and drop out. The surviving \nTasks{} tasks have short-budget agreement dense enough to learn a reference and concentrate in the applications with the shortest ideal paths. The 50-step budget confirms this reading. The same pipeline admits \nTasksFifty{} tasks spanning all \nAppsFifty{} OSWorld applications once consensus can form (Appendix~\ref{sec:eval-rq9}).

\begin{table}[t]
\centering
\small
\setlength{\tabcolsep}{4pt}
\begin{tabular*}{\linewidth}{@{\extracolsep{\fill}}lcccc@{}}
\toprule
\textbf{Application} & \textbf{Tasks} & \textbf{A3} & \textbf{DTW} & \textbf{Dom-acc} \\
\midrule
Chrome             & 21 & 6.36 & 0.203 & 82.6\% \\
GIMP               &  2 & 6.41 & 0.033 & 100.0\% \\
LibreOffice Writer &  4 & 5.52 & 0.119 & 77.8\% \\
\bottomrule
\end{tabular*}
\caption{Per-application breakdown of the \nTasks-task evaluation at \stepBucket{} steps (passing-trace means for A3 and DTW and dominator-tree outcome accuracy over all trace--agent pairs). GIMP's low DTW reflects that its two tasks have short and visually distinctive consensus paths that agents follow closely.}
\label{tab:per-app}
\end{table} The full pool covers \nModels{} agents, including OpenAI o3~\cite{openai2025o3}, Claude-3.7-Sonnet~\cite{anthropic2025claude37} and Claude-4-Sonnet~\cite{anthropic2025claude4}, the Doubao 1.5 vision-pro thinking model~\cite{seed2025doubao}, two Jedi-7B variants~\cite{xie2025jedi}, Kimi-VL~\cite{kimi2025kimivl}, two OpenCUA configurations~\cite{wang2025opencua}, four UI-TARS variants~\cite{qin2025uitars,uitars15}, and the AutoGLM family~\cite{liu2024autoglm}. The 50-step pool also has \nModelsFifty{} agents. It replaces Doubao, Kimi-VL and UI-TARS-0717 with o3-GTA1~\cite{yang2025gta1} and the leaderboard agents AGI-0 and UiPath-GPT-5~\cite{osworldverified}. Across the \nTasks{} tasks we score \nPassingTraces{} passing and \nFailingTraces{} failing trace--agent pairs for $\nPassingTraces{} + \nFailingTraces{} = 376$ trace evaluations in total.

For each task we use $N-1$ consensus passing traces to build the reference and reserve the remaining $1$ as a held-out positive check. The visual equivalence tier merges a pair outright when the perceptual-hash Hamming distance is at most $6$, SSIM is at least $0.90$, and at most 5\% of pixels change. All other pairs escalate to the semantic tier. The semantic tier uses GPT-5.2-chat~\cite{openai2025gpt52} with task-conditioned criteria as described in Section~\ref{sec:ground-truth}. The dominator tree is rooted at the unique initial state and spans the consensus terminal class.

Reference construction and scoring both call a multimodal LLM judge for borderline pairs at the semantic equivalence tier. Because the visual tier settles near-identical pairs without an LLM call and a per-process cache reuses every prior judgment, the marginal cost of evaluating a new agent on an already-built reference is dominated by the per-trace matcher rather than by reference construction.

The \osworldv{} checker's PASS/FAIL labels serve as ground truth for the outcome-agreement and baseline comparisons of RQ3. The process metrics of RQ1 and RQ5 do not depend on this label except for splitting traces into the passing and failing classes used by the metric families.

\subsection{Reference Statistics}
\label{app:stats}
\label{sec:eval-stats}

The size of the merged state machine and the depth of the extracted dominator subtree
together capture how much structural agreement \toolname{} found among the consensus
passing traces for each task. These statistics
describe the shape of the reference on the \nTasks-task OSWorld evaluation and
address the multi-pathing concern that any dominator-based
framework must answer.

\begin{table}[t]
\centering
\small
\setlength{\tabcolsep}{4pt}
\begin{tabular*}{\linewidth}{@{\extracolsep{\fill}}lrrrr@{}}
\toprule
\textbf{Per-task statistic} & \textbf{Mean} & \textbf{Med.} & \textbf{Min} & \textbf{Max} \\
\midrule
Passing trace--agent pairs        & \refPassingMean   & \refPassingMedian   & \refPassingMin   & \refPassingMax   \\
Consensus traces                  & \refConsensusMean & \refConsensusMedian & \refConsensusMin & \refConsensusMax \\
Merged traces (post-holdout)      & \refMergedMean    & \refMergedMedian    & \refMergedMin    & \refMergedMax    \\
Merged-graph nodes $|V_G|$        & \refVGMean        & \refVGMedian        & \refVGMin        & \refVGMax        \\
Merged-graph edges $|E|$          & \refEGMean        & \refEGMedian        & \refEGMin        & \refEGMax        \\
Dominator milestones $|V_D|$      & \refVDMean        & \refVDMedian        & \refVDMin        & \refVDMax        \\
Dominator longest path            & \refDomPathMean   & \refDomPathMedian   & \refDomPathMin   & \refDomPathMax   \\
$|V_D|/|V_G|$ depth ratio         & \refRatioMean     & \refRatioMedian     & \refRatioMin     & \refRatioMax     \\
Calibration LLM judgments         & \refLlmCallsMean  & \refLlmCallsMedian  & \refLlmCallsMin  & \refLlmCallsMax  \\
\bottomrule
\end{tabular*}
\caption{Reference size and cost across the \stepBucket-step tasks. The merged-graph rows ($|V_G|$, $|E|$, merged traces, $|V_D|/|V_G|$ and equivalence judgments) cover \refGraphN{} of the \nTasks{} tasks and the other rows cover all of them.}
\label{tab:reference-stats}
\end{table}

Table~\ref{tab:reference-stats} summarizes the reference-model sizes. The merged state machine has a median of \refVGMedian{} nodes and \refEGMedian{} edges. It ranges from single-node graphs on tasks whose success changes only state that a screenshot does not show (\eg \texttt{chrome/06fe7178}, \texttt{gimp/045bf3ff}) up to \refVGMax{} nodes on the most strategy-diverse task. Each reference costs a median of \refLlmCallsMedian{} pairwise terminal-equivalence judgments (mean \refLlmCallsMean{}, up to \refLlmCallsMax{} on the largest consensus sets). These judgments are the bulk of \toolname{}'s per-task LLM expenditure.

The dominator subtree extracted from that graph is far smaller. The subtree has a median of \refVDMedian{} milestones (mean \refVDMean{}) and a median longest path of \refDomPathMedian{}. The depth ratio $|V_D|/|V_G|$ has median \refRatioMedian{} (mean \refRatioMean{}). \refDeepN{} of the \nTasks{} tasks retain an intermediate milestone ($|V_D|\ge 3$), as do \refDeepCountFifty{} of the \refTotalFifty{} references at 50 steps (\refDeepPctFifty{}). The remaining \refShallowN{} collapse to the initial-plus-terminal pair ($|V_D|\le 2$) because their consensus passers agree only on where they start and where they finish. The depth does not follow graph size. Across the corpus $|V_G|$ and $|V_D|$ have Pearson correlation \refVgVdPearson{}. Deeper subtrees cluster on small and medium graphs. A large merged graph does not reliably compress to a deep subtree and disjoint passing strategies collapse the subtree toward the terminal class regardless of graph size. On \refSingleFifteen{} of \refTotalFifteen{} tasks at \stepBucket{} steps and \refSingleFifty{} of \refTotalFifty{} at 50 steps every screen of every passer merges into a single state, because the task changes state that a screenshot does not show, such as a file, a setting or a user account. Such a reference accepts any trace and needs the non-visual state encoder discussed in the Limitations section.

We also derive a per-task reference confidence score from terminal-calibration artifacts that combines the consensus-set size, the pass-2 equivalence agreement rate (the share of terminal pairs the second calibration pass judged equivalent), and the agent-retention rate (the fraction of candidate traces kept in the consensus component). The score tracks downstream evaluation quality. Its Pearson correlation with native dominator-tree accuracy against the \osworldv{} checker is \confDomAccFifteen{} at the 15-step bucket and \confDomAccFifty{} at the 50-step bucket, and its correlation with the cross-bucket Jaccard of Appendix~\ref{sec:eval-rq10} is \confJaccardFifteen{} and \confJaccardFifty{} respectively. At a confidence threshold of $0.60$ the score flags \nLowTrustFifteen{} of \nTasks{} \stepBucket-step references and \nLowTrustFifty{} of \nTasksFifty{} 50-step references as low-trust. A future leaderboard built on \toolname{} can filter or down-weight these tasks.

The merged-graph shape also decides how \toolname{} handles two passing
agents that solve a task through entirely disjoint UI strategies. On our OSWorld slice the
dominator subtree retains intermediate milestones on the \refDeepN{} tasks whose
consensus passers share a visual backbone and collapses toward the terminal class on the
\refShallowN{} where they do not (Table~\ref{tab:reference-stats}). It therefore never
over-commits to milestones the passers disagree on. Because the dominator tree captures the
application states every passing run must pass through rather than the action sequences
between them it tolerates micro-variations such as menu navigation versus keyboard
shortcuts whenever both routes reach a shared visual milestone. A subtree that
compresses to the initial-plus-terminal pair signals that the consensus passers follow
disjoint high-level strategies. \toolname{} then declines to enforce a false milestone
consensus and accepts reduced resolution on \emph{\metricProg} instead. In highly
non-linear environments where strategy diversity is the rule \toolname{} could add
a community-detection or path-clustering step that builds strategy-specific reference
graphs and aggregates the metrics across clusters. We have not implemented that extension
and leave it as future work.

\section{Additional Results}
\label{app:results}
\subsection{Per-Agent Results at 15 Steps}
\label{app:rq1-15}
\label{sec:eval-rq1}

Agents that all pass the official \osworldv{} check on the same task are tied under the outcome signal. This subsection asks whether \emph{\metricOpt} recovers the behavioral differences hidden inside that tie.

Because every task in the \stepBucket-step evaluation has at least two agents that pass the official \osworldv{} check all \nCoPassingTasks{} tasks contribute to the co-passing analysis. We separate co-passing agents on \emph{\metricOpt} using two distances from the consensus reference. One is the step-invariant DTW over per-step perceptual-hash and SSIM state distances (Appendix~\ref{sec:eval-rq11}) and the other is the node-count edit distance A3 of Equation~\ref{eq:sopt}.

The node-count metric A3 exposes variation the benchmark hides. On the Amazon-privacy task of Section~\ref{sec:intro} the \headlineNCoPass{} agents that pass the checker have A3 ranging from $\headlineMinAThree{}$ for the cleanest passer to $\headlineMaxAThree{}$ for the messiest. This 14-step gap arises on a trajectory whose ideal length is two states and the leaderboard records it as a flat tie. Table~\ref{tab:rq1-perm} orders the agents by DTW and reports A3 beside it.

\begin{table}[t]
\centering
\footnotesize
\setlength{\tabcolsep}{4pt}
\begin{tabular*}{\linewidth}{@{\extracolsep{\fill}}lccc@{}}
\toprule
\textbf{Agent} & \textbf{$n$} & \textbf{DTW} [95\% CI] & \textbf{A3} \\
\midrule
Jedi-7B-4o               & 18 & \textbf{0.145} [0.10, 0.20] & 5.83 \\
OpenCUA-A3B              & 13 & 0.172 [0.10, 0.25] & 7.08 \\
UI-TARS-72B-DPO          & 19 & 0.175 [0.13, 0.22] & 5.05 \\
Jedi-7B-o3               & 22 & 0.185 [0.14, 0.23] & 5.95 \\
OpenCUA-Qwen2-7B         &  8 & 0.189 [0.10, 0.27] & 4.62 \\
UI-TARS-0717             & 19 & 0.192 [0.15, 0.24] & 7.21 \\
Doubao-1.5-VL-Thinking   & 16 & 0.195 [0.14, 0.25] & 5.31 \\
Claude-3.7-Sonnet        & 19 & 0.207 [0.15, 0.26] & 7.11 \\
UI-TARS-1.5-7B           & 14 & 0.210 [0.13, 0.30] & 9.00 \\
Kimi-VL-A3B              & 10 & 0.210 [0.13, 0.31] & 5.90 \\
AutoGLM                  & 21 & 0.217 [0.17, 0.27] & \textbf{3.48} \\
Claude-4-Sonnet          & 18 & 0.222 [0.16, 0.28] & 8.44 \\
AutoGLM-V                & 17 & 0.227 [0.17, 0.28] & 3.82 \\
UI-TARS-1.5-7B-v1        & 12 & 0.239 [0.15, 0.33] & 8.17 \\
\bottomrule
\end{tabular*}
\caption{Per-agent \emph{\metricOpt} on the co-passing subset of the \nTasks-task evaluation at \stepBucket{} steps, ranked by LOAO DTW with bootstrap 95\% CIs. A3 is the distance from ideal. Bold marks the best in each column, and o3, with fewer than five co-passing traces, is omitted. AutoGLM and AutoGLM-V are best by A3 (shortest traces) yet mid-to-bottom by DTW.}
\label{tab:rq1-perm}
\end{table}

\loaoBestDtwFifteenAgent{} follows the reference routes most closely (LOAO DTW \loaoBestDtwFifteen{}) whereas \loaoWorstDtwFifteenAgent{} strays furthest (\loaoWorstDtwFifteen{}). Because the bootstrap intervals overlap for adjacent agents both DTW and A3 resolve the leader and trailer \emph{groups} rather than a fully ordered ranking. The DTW and A3 orderings \emph{disagree}. AutoGLM and AutoGLM-V are the two best agents by A3 with the shortest traces yet they sit mid-to-bottom by DTW. They reach the goal through short non-canonical routes that stray far from the consensus path (Section~\ref{sec:rq-views} and Appendix~\ref{sec:eval-rq11}). Outcome-only scoring separates none of these agents on this subset.

The process metrics therefore separate co-passing agents that the outcome signal treats as tied and the two optimality measures order them differently (Section~\ref{sec:rq-views}).

\subsection{50-Step Replication}
\label{sec:eval-rq9}

The \stepBucket-step bucket admits trajectories with short ideal paths and may understate the differentiation that process metrics provide at longer horizons. We replicate the main analysis on the 50-step bucket.

The 50-step replication is larger than the \stepBucket-step evaluation along every axis. At the 50-step budget the evaluation expands to \nTasksFifty{} tasks across \nModelsFifty{} agents with \nPassingTracesFifty{} passing traces. Because all \nCoPassingTasksFifty{} tasks have at least two co-passing agents every task contributes to the co-passing analysis. These \nTasksFifty{} tasks span all \nAppsFifty{} OSWorld application domains rather than the \nAppsFifteen{} that survive at \stepBucket{} steps. The longer budget lets enough independent runs reach a stable terminal state in the harder applications (GIMP, LibreOffice Calc/Impress, VLC, Thunderbird, VS Code, multi-application, and OS tasks) to clear the consensus threshold. The narrow \nAppsFifteen-application composition of the \stepBucket-step slice therefore comes from the admission funnel at a short budget rather than from the framework and disappears once the budget is long enough for consensus to form across the full benchmark.

Failing runs at 50 steps are scored separately in Section~\ref{sec:rq-fail}. In the archives the same agents pass \archivePassFifty{} of all 50-step runs and \admittedPassFifty{} of runs on the admitted tasks, and the agents passing a task differ widely in how they pass it.

Process-metric differentiation widens with the budget. The per-task A3 spread between the cleanest and the messiest co-passer averages \meanAThreeSpreadFifty{} steps with a median of \medianAThreeSpreadFifty{} and a maximum of \maxAThreeSpreadFifty{} against \meanAThreeSpread{}, \medianAThreeSpread{}, and \maxAThreeSpread{} at the \stepBucket-step bucket. Per-agent mean A3 across the co-passing subset ranges from \bestMeanAThreeFifty{} for the cleanest agent (AutoGLM-V) to \worstMeanAThreeFifty{} for the messiest (UI-TARS-1.5-7B-v1) over a roughly threefold range. The A3 ordering that separated agents at \stepBucket{} steps still separates them at 50 steps with higher contrast because the budget gives more room for inefficient trajectories to accumulate excess states.

Table~\ref{tab:rq9-step50} reports the per-agent leaderboard at 50 steps. An outcome-only leaderboard ties the agents that pass a task whereas \toolname{} separates them over a roughly threefold range of mean A3 (\bestMeanAThreeFifty{}--\worstMeanAThreeFifty{}). The ordering is stable across budgets. On the \rqNineNmatched{} agents evaluated at both the \stepBucket- and 50-step buckets, per-agent mean A3 is positively and significantly rank-correlated across budgets (Spearman $\rho{=}\rqNineSpearman$, $p{=}\rqNineSpearmanP$, bootstrap 95\% CI [\rqNineSpearmanCIlo, \rqNineSpearmanCIhi], and Pearson $r{=}\rqNinePearson$, $p{=}\rqNinePearsonP$). The interval is wide at $n{=}\rqNineNmatched$ agents but excludes zero. Absolute A3 grows at the larger budget because every agent accrues more distance from ideal when given more room to wander. The agents that traverse the reference most cleanly stay the same and the metric therefore captures a budget-robust property of an agent rather than an artifact of a particular step cap. Because bootstrap intervals overlap for adjacent agents at \stepBucket{} steps (Appendix~\ref{app:rq1-15}) the metrics there separate leading and trailing groups rather than a strict order. Table~\ref{tab:rq9-step50} reports A3 and DTW side by side. Under LOAO DTW the 50-step agents separate over the range \loaoBestDtw{}--\loaoWorstDtw{}, and the A3/DTW inversion is sharpest at this budget (Section~\ref{sec:rq-views}).

\subsection{Human Evaluation}
\label{sec:eval-rq6}

\paragraph{Pilot.} We ran a pilot to test whether a process metric agrees with human judgment on the cases the official benchmark calls a tie. From the \stepBucket-step tasks we drew \rqSixNItems{} pairs of co-passing trajectories that both pass the \osworldv{} checker and span $\Sopt$ gaps from near-ties to clear differences. Each trajectory was rendered as a step-by-step screenshot grid with the action taken at each step. Agent identities were hidden and the order of the two trajectories was randomized so that each annotator saw only ``Agent A'' and ``Agent B''. Two annotators (both authors) independently judged which trajectory in each pair completed the task more cleanly on a five-point scale from ``A much cleaner'' to ``B much cleaner''.

On the \rqSixAccN{} pairs where both the first annotator and $\Sopt$ gave a non-tie verdict, that annotator preferred the higher-$\Sopt$ trajectory in \rqSixAccPct{} of cases, and the graded choice correlates with the signed $\Sopt$ gap at Kendall $\tau = \rqSixTauSopt$. The two annotators agree at quadratic-weighted Cohen's $\kappa=\rqSixKappa$~\cite{cohen1968weighted} ($\kappa=\rqSixKappaThree$ when the five-point scale is collapsed to A, tie or B). The second annotator preferred the higher-$\Sopt$ trajectory on \rqSixAccTwoPct{} of \rqSixAccTwoN{} non-tie pairs and their graded choice correlates with the $\Sopt$ gap at $\tau=\rqSixTauSoptTwo$. Raw step count predicts both annotators about as well ($\tau=\rqSixTauSteps$ and \rqSixTauStepsTwo{}, with the shorter trajectory preferred in \rqSixShortWins{} of \rqSixShortN{} and \rqSixShortWinsTwo{} of \rqSixShortNTwo{} non-tie pairs), so the pilot cannot separate $\Sopt$ from a preference for shorter trajectories. With DTW normalized as in Tables~\ref{tab:rq9-step50} and~\ref{tab:rq1-perm}, the graded choices correlate with the DTW gap at $\tau=\pilotTauDtwOne$ and \pilotTauDtwTwo{} for the two annotators (\pilotTauDtwLoaoOne{} and \pilotTauDtwLoaoTwo{} under LOAO).

\paragraph{Equal-length study.} Because the pilot confounds cleanliness with length, the second study of Section~\ref{sec:rq-human} compares passing trajectories of exactly equal length. We drew co-passing pairs from the consensus sets at both budgets whose two trajectories have the same number of steps and whose LOAO DTW differs by at least 0.05, with at most two pairs per task, which gave \elNFifteen{} pairs at \stepBucket{} steps and \elNFifty{} at 50 steps. The interface, rubric and question are those of the pilot, and the annotators are two graduate researchers who are not authors. We count a pair as decisive when the mean of the two annotators' judgments is not zero. Table~\ref{tab:equal-length} reports how often the decisive judgment favors the trajectory with the lower DTW. No subset shows a preference for lower DTW, whichever reference the DTW is computed against.

\begin{table}[t]
\centering
\small
\setlength{\tabcolsep}{4pt}
\begin{tabular*}{\linewidth}{@{\extracolsep{\fill}}lccc@{}}
\toprule
\textbf{Pairs} & \textbf{$n$} & \textbf{Lower DTW wins} & \textbf{$\tau$} \\
\midrule
All pairs                         & 54 & 5 / 12 & $-0.06$ \\
$\Sopt$ tied                      & 46 & 4 / 8  & $-0.05$ \\
$\Sopt$ tied, $\ge 5$ steps       & 28 & 3 / 6  & $-0.06$ \\
At \stepBucket{} steps            & 19 & 2 / 3  & $-0.12$ \\
At 50 steps                       & 35 & 3 / 9  & $-0.01$ \\
DTW gap $\ge 0.15$                & 36 & 3 / 9  & $+0.02$ \\
\midrule
$\Sopt$ tied, in-sample DTW       & 46 & 3 / 8  & $-0.09$ \\
$\Sopt$ tied, best-route DTW      & 46 & 4 / 8  & $-0.02$ \\
\bottomrule
\end{tabular*}
\caption{Equal-length human study. ``Lower DTW wins'' counts the decisive pairs on which the annotators' mean judgment favors the trajectory with the lower LOAO DTW, and $\tau$ is Kendall's correlation between the mean judgment and the signed DTW gap. The last two rows use DTW against the in-sample reference and against the best-matching reference route instead. No sign test is significant ($p\ge0.5$).}
\label{tab:equal-length}
\end{table}

The annotators agree on the direction of their judgment on \elSignAgree{} of \elN{} pairs, call \elMutualTies{} pairs equally clean together, and choose opposite trajectories on \elOpposite{} pairs. When both are decisive they agree on 5 of 7 pairs. The low quadratic-weighted $\kappa$ of \elKappa{} reflects how rarely either annotator departs from a tie.

\subsection{External Validation against OSWorld-Human}
\label{app:osworld-human}
\label{sec:eval-rq8}

We compare against OSWorld-Human~\cite{osworldhuman}, which annotates a minimal human trajectory for every OSWorld task and scores an agent's efficiency against its step count. We replace the human step count with the length of the shortest path through \toolname{}'s merged graph, which needs no annotation. The two counts agree within one step on \smHumanWithinOne{} of the \nHumanEvaluable{} tasks where both are defined and their median difference is \smHumanMedianDelta{}.

The shortest root-to-terminal path in the merged state machine is the shortest route that the merged passing traces expose. It differs from the ideal trajectory of A3, which runs through the dominator subtree. OSWorld-Human defines its step-efficiency metric WES+ from the step counts of its annotated trajectories. We use the human annotations as an external reference and run two complementary comparisons. Even when no single agent in our consensus set executes a task optimally the union of several non-optimal passing traces can expose the human-annotated structure as a route through the merged graph.

The first comparison, a step-count alignment, checks whether the shortest root-to-terminal path through our merged graph agrees with the human-defined step count. OSWorld-Human provides each task as a list of grouped actions, and the scoring formula in their release uses \texttt{len(grouped)} as the expected step count for the agent. We substitute \toolname{}'s shortest root-to-terminal path length on the 50-step merged state machine and compare against \texttt{human\_grouped} on the \nHumanEvaluable{} tasks where both quantities are defined (tasks that the OSWorld-Human annotators mark unsolvable are excluded). On the evaluable subset the two counts agree exactly on \smHumanExact{} of tasks, within $\pm 1$ on \smHumanWithinOne{}, and within $\pm 2$ on \smHumanWithinTwo{}. The median delta is \smHumanMedianDelta{} and the mean is $\smHumanMeanDelta$ steps. The single-app subset (\nHumanSingleApp{} tasks across eight applications) accounts for nearly all of the agreement. The cross-app subset (\nHumanMultiApp{} multi-application tasks) shows a systematic shortfall with a mean difference of $\smHumanMultiappMeanDelta$ steps because few agents pass long cross-app workflows under the 50-step budget and the resulting merged graphs are correspondingly small. On single-app tasks the trace-derived shortest path can therefore replace the hand-annotated step count and a WES+-style efficiency metric can be computed from passing traces without per-task human annotation.

The second comparison, an LLM-judged semantic alignment, goes beyond step counts and checks whether the agent and the human are doing semantically equivalent things at each step. For each task we extract the action sequence of the canonical consensus passing agent from its trajectory log and ask a multimodal LLM to align that sequence against the OSWorld-Human grouped-action sequence, mapping every agent step to at most one human group (or marking it incidental). The alignment yields two coverage measures per task. \emph{Human-step coverage} is the fraction of human-defined milestones that some agent step matched, and \emph{agent-step coverage} is the fraction of agent steps that mapped to a human-defined milestone. Across the \nLayerTwo{} evaluable tasks the median human-step coverage is \layerTwoMedianHumanCov{} (the median canonical agent covers every human-defined milestone) and the median agent-step coverage is \layerTwoMedianAgentCov{} (the median canonical agent takes roughly $\layerTwoStepInflation \times$ as many actions as the human reference per covered milestone). The mean values are \layerTwoMeanHumanCov{} and \layerTwoMeanAgentCov{} respectively, and \layerTwoHumanCovFullN{} of \nLayerTwo{} tasks (\layerTwoHumanCovFullFrac{}) have full human-step coverage. The twofold inflation we measure agrees with the $1.4$--$2.7\times$ step-efficiency gap that OSWorld-Human reports. Our alignment further shows that the inflation lies in incidental actions rather than in missed milestones.

The semantic alignment also exposes a distinct behavioral pattern that step-count metrics cannot detect. A total of \layerTwoAgentCovZeroN{} of \nLayerTwo{} tasks (\layerTwoAgentCovZeroFrac{}) have \emph{zero} agent-step coverage. On these tasks the canonical agent passed but took a route that maps to no human milestone. The LLM judge flags these routes as programmatic shortcuts (terminal commands, scripting, copy-paste replacing drag-and-drop) or alternative UI affordances. A pure step-count metric would score these tasks as maximally efficient because the agent finished quickly even though its route departs from the intended human workflow. The semantic alignment surfaces that distinction.

In short \toolname{}'s merged-PTA shortest path matches OSWorld-Human's hand-annotated step counts (\smHumanWithinOne{} of tasks within $\pm 1$ step, median delta \smHumanMedianDelta{}, mostly on single-app tasks) and so makes a WES+-style efficiency metric derivable from passing traces alone. The semantic alignment places the $\layerTwoStepInflation \times$ step inflation in incidental actions rather than missed milestones and isolates \layerTwoAgentCovZeroN{} passing tasks whose route touches no human milestone, which count-based efficiency metrics cannot see.

The semantic shortcut rate varies across applications. Programmatic shortcuts account for \shortcutVlc{} of canonical VLC traces, \shortcutCalc{} of LibreOffice Calc traces, \shortcutWriter{} of LibreOffice Writer traces, and \shortcutOS{} of OS traces, whereas Chrome, GIMP, and Thunderbird stay at \shortcutChrome{}. The split follows what a competent agent can accomplish through a terminal or scripting interface, and tasks whose success conditions are visible through the UI alone do not invite shortcuts.

\subsection{Agreement with the OSWorld Checker}
\label{app:rq2}
The counts in this subsection include the traces merged into each reference, which the reference accepts almost by construction. Section~\ref{sec:rq-ground} reports agreement on held-out traces only.

\label{sec:eval-rq2}

A process-metric framework is only useful if its model of success is grounded in the same task semantics the official benchmark encodes. We check grounding by deriving a PASS/FAIL prediction from the dominator tree (\texttt{dom\_tree\_predicts\_pass} holds when the trace covers in order every dominator milestone on a path to a final state) and comparing it with the \osworldv{} checker over the same \nPassingTraces{} passing and \nFailingTraces{} failing trace--agent pairs.

\begin{table}[t]
\centering
\small
\setlength{\tabcolsep}{4pt}
\begin{tabular*}{\linewidth}{@{\extracolsep{\fill}}lcc@{}}
\toprule
              & \textbf{OSWorld pass} & \textbf{OSWorld fail} \\
\midrule
\toolname{} pass & \domTP{} (TP)         & \domFP{} (FP)         \\
\toolname{} fail & \domFN{} (FN)         & \domTN{} (TN)         \\
\bottomrule
\end{tabular*}
\caption{Confusion matrix of \toolname's dominator-tree decision against the \osworldv{} checker, aggregated over all \nPassingTraces{} passing and \nFailingTraces{} failing trace--agent pairs in the \nTasks-task evaluation. Accuracy is \domAcc{}, precision \domPrec{}, recall \domRec{}, $F_1$ \domFOne{}.}
\label{tab:rq2-confusion}
\end{table}

The dominator-tree decision agrees with the \osworldv{} checker on \agreeOSWorld{} of the \nPassingTraces{} $+$ \nFailingTraces{} $= 376$ trace--agent pairs, with precision \domPrec{} and recall \domRec{} (Table~\ref{tab:rq2-confusion}). Recall exceeds precision, so the dominator tree is less likely to miss a true pass than to introduce a spurious one. Both kinds of disagreement are informative.

The 44 false positives concentrate on tasks whose dominator path is short and visually unambiguous. On the privacy-cookies task \texttt{chrome/06fe7178} four agents reach the same end-state screenshots as the consensus passers, but the \osworldv{} checker inspects the underlying Chrome profile file rather than the screenshot and returns FAIL. \toolname{}'s visual-only state representation cannot distinguish the agent that cleared the right cookies from the agent that visited the right page without committing the change. This boundary marks the inherent limitation of screenshot-only evaluation. The 21 false negatives go the other way. The \osworldv{} checker is satisfied by intermediate state that does not advance the dominator path the consensus traces agree on. These cases cluster on tasks with high-level success conditions (file content changes, settings flags) where multiple superficially different terminal screens can all satisfy the check.

The disagreements do not affect the process metrics. RQ1 uses the optimality metrics over passing traces and never consults \texttt{dom\_tree\_predicts\_pass}, and RQ5 uses D1 and D2 over failing traces independently of the binary verdict. Agreement with the checker grounds the reference, and the process metrics build on it. Overall the dominator decision agrees with the \osworldv{} checker on \domAcc{} of trace evaluations over \nTasks{} tasks, and its disagreements have legible visual-versus-state causes.

\subsection{Comparison against Baselines}
\label{sec:eval-rq3}

A strong baseline for a process-metric framework is itself trajectory-aware. It consumes the full action sequence of a trace and emits a comparison signal against a reference trace, rather than reading only the terminal state. Sequence-similarity measures such as edit distance~\cite{levenshtein1966binary}, BLEU~\cite{papineni2002bleu}, and ROUGE~\cite{lin2004rouge} fit this requirement and need no benchmark-specific construction.

The first comparison places \toolname{}'s dominator-tree decision beside two final-state oracles that need no reference construction. An \emph{LLM judge} reads the final screenshot and the instruction and returns PASS/FAIL, and a \emph{reference-screenshot} baseline matches the candidate's final screen against the consensus passers' final screens. To compare on equal footing we recompute all three methods on the identical \blnSharedTraces-trace / \blnSharedTasks-task subset that the baselines cover (the dominator-tree confusion matrix of Appendix~\ref{app:rq2} spans 4 additional LibreOffice Writer tasks the baselines do not).

On all traces including those merged into the reference, and as a PASS/FAIL predictor, the reference-screenshot comparator attains the highest accuracy (\blnRefAccShared{}) slightly above \toolname{} (\domAccShared{}) while \toolname{} leads on recall (\domRecShared{}). A well-tuned final-screenshot match is competitive on the bit and its accuracy edge over \toolname{} is not statistically significant. A McNemar exact test on the \blnSharedTraces{} paired per-trace predictions gives $p{=}\mcnemarP$ (\mcnemarDomWins{} discordant pairs favor \toolname{}, \mcnemarRefWins{} favor the baseline). Both baselines collapse an entire trajectory to a single bit and therefore cannot provide the co-passing separation and budget-robust ranking of RQ1 or the milestone-level failure diagnosis of RQ5. \toolname{} matches their outcome agreement and also emits the full process-metric vector they cannot.

The second comparison is against \emph{trajectory-aware} baselines that, like \toolname{}, consume the whole action sequence. We serialize each trace's actions into verb-level tokens and score every candidate against the task's consensus reference traces with normalized edit-distance similarity, sentence BLEU, and ROUGE-L (all LLM-free). On all traces including the merged ones and at their own best-$F_1$ operating points the sequence baselines trail \toolname{} as outcome predictors. Edit distance reaches \blnLevAcc{} accuracy ($F_1$ \blnLevFOne{}), ROUGE-L \blnRougeAcc{} (\blnRougeFOne{}), and BLEU \blnBleuAcc{} (\blnBleuFOne{}) against \toolname{}'s \domAcc{} on the same \blnSeqTraces{} traces. They fall behind because a passing run that reaches the milestones through a different keystroke sequence looks far from the reference under token edit distance. On the co-passing subset (\nSeqCoPass{} passing traces, all valid) sequence similarity is only weakly rank-correlated with \toolname{}'s economy score (Spearman of edit-distance similarity with $\Sopt$ $=\seqLevSoptRho$, ROUGE-L $=\seqRougeSoptRho$). Token-level distance and dominator-tree alignment measure different properties and the sequence baselines penalize legitimate alternative traversals (hotkey vs.\ menu, reorderable steps) that the dominator-tree alignment accepts as valid.

Overall \toolname{} is statistically indistinguishable from the strongest final-state baseline on raw outcome agreement (McNemar $p{=}\mcnemarP$) and also produces a process-metric vector. On all traces it outpredicts the trajectory-aware sequence baselines by \mbox{7--21\,pp} accuracy because the dominator-tree alignment abstracts above the token sequence and generalizes across valid alternative paths, and on held-out traces it matches them (Section~\ref{sec:rq-ground}). Their token-level distance only weakly tracks economy ($\rho\le\seqLevSoptRho$).

\subsection{Step-Invariance of the Path-Distance Metric}
\label{sec:eval-rq11}

The A3 metric in \emph{\metricOpt} counts the edit cost of bringing a candidate trace onto the ideal path through the dominator subtree. We normalize A3 by the ideal-path length in Equation~\ref{eq:sopt} on the assumption that the residual would carry trajectory information independent of how long the trace happened to be. We test that assumption by computing dynamic time warping (DTW)~\cite{sakoe1978dynamic} on per-step perceptual-hash and SSIM state distances as an explicitly step-invariant alternative and report the Pearson correlation of each metric with raw trace length.

\begin{table}[t]
\centering
\footnotesize
\setlength{\tabcolsep}{4pt}
\begin{tabular*}{\linewidth}{@{\extracolsep{\fill}}lc@{}}
\toprule
\textbf{Metric ($n=\nDtwRecords$)} & \textbf{$r$ with trace length} \\
\midrule
A3 (inside $\Sopt$)           & $+\corrAThreeTraceLen{}$ \\
DTW (pHash and SSIM)            & $\corrDtwTraceLen{}$ \\
\bottomrule
\end{tabular*}
\caption{Correlation of two trajectory-distance metrics with the raw step count of the trace. A3 inherits $98\%$ of its variance from trace length ($R^2 \approx 0.98$), whereas DTW on phash and SSIM state distances is uncorrelated with it when pooled over traces ($r=\corrDtwTraceLen$).}
\label{tab:rq11-stepinvariance}
\end{table}

Table~\ref{tab:rq11-stepinvariance} shows the result. A3 inherits $98\%$ of its variance from raw step count, as expected for a count of excess states. The normalization in Equation~\ref{eq:sopt} mitigates but does not remove this. The component score $\Sopt$ still correlates $\corrSoptTraceLen{}$ with trace length ($R^2\approx\rsqSoptTraceLen$, versus $R^2\approx0.98$ for raw A3), so normalization removes about half of the confound rather than eliminating it. DTW on phash and SSIM distances is uncorrelated with both trace length and A3 itself ($r=\corrDtwAThree{}$) when pooled over traces, so it captures a trajectory-divergence signal that A3 does not. Within a task it decreases slightly with trace length (mean Spearman $\dtwLenWithinPaper$ in-sample and $\dtwLenWithinLoao$ under LOAO) because the alignment cost is normalized by the longer of the two sequences.

\paragraph{Choice of reference path.} DTW aligns a trace to one fixed route per task, the longest root-to-terminal path through the merged state machine. That route has the most steps but often follows a single passer, so it charges valid alternatives. Table~\ref{tab:path-choice} compares it under LOAO with two alternatives, the shortest root-to-terminal path and the best-matching route, which aligns the trace to whichever root-to-terminal walk through the graph fits it best. The best-matching route removes most of the within-task length dependence, but a run shorter than every reference route still scores worse because it skips reference states. The shortest path aligns every trace to one route that is often atypical, which shifts the ranking and adds a positive length correlation. The ranking therefore depends on the choice of path. We keep the longest path as the primary reference so that each task has one fixed route, and the released implementation reports all three.

\begin{table}[t]
\centering
\small
\setlength{\tabcolsep}{3pt}
\begin{tabular*}{\linewidth}{@{\extracolsep{\fill}}lccc@{}}
\toprule
\textbf{Reference} & \textbf{vs.\ longest} & \textbf{vs.\ in-sample} & \textbf{Len.} \\
\midrule
Longest path       & --                                              & \loaoRhoFifty{} / \loaoRhoFifteen{}                   & $\dtwLenWithinLoao$ \\
Best-matching route & \pathBestVsLoaoFifty{} / \pathBestVsLoaoFifteen{} & \pathBestVsPaperFifty{} / \pathBestVsPaperFifteen{} & $\pathBestLenWithin$ \\
Shortest path      & \pathShortVsLoaoFifty{} / \pathShortVsLoaoFifteen{} & \pathShortVsPaperFifty{} / \pathShortVsPaperFifteen{} & $\pathShortLenWithin$ \\
\bottomrule
\end{tabular*}
\caption{Reference path for DTW under LOAO. The first two columns give the Spearman correlation of the per-agent ranking with the LOAO longest-path ranking and with the in-sample longest-path ranking, at 50 / \stepBucket{} steps. ``Len.'' is the mean within-task Spearman correlation of DTW with trace length at 50 steps.}
\label{tab:path-choice}
\end{table}

Per-agent LOAO DTW at 50 steps ranges from \loaoBestDtw{} for the most conforming agent to \loaoWorstDtw{} for the least conforming, and the per-agent ordering under DTW does not coincide with the ordering under A3. The families that pass the most tasks (and therefore dominate the OSWorld leaderboard) are not the families whose passing trajectories hew closest to the consensus path. The inversion is sharp at the top. AutoGLM and AutoGLM-V have the two lowest A3 values at \stepBucket{} steps (Table~\ref{tab:rq1-perm}) yet are among the three \emph{highest}-DTW agents at 50 steps (Table~\ref{tab:rq9-step50}, up to \loaoWorstDtw{}). The Claude family sits near the bottom on A3 at 50 steps but has the lowest DTW (\loaoBestDtw{}). Because DTW is step-invariant and A3 is largely step count, this is the signature expected if AutoGLM accumulates few states (low A3) by taking short, non-canonical routes that are nonetheless far from the consensus path (high DTW). The same observation also appears at the per-trajectory level as the programmatic-shortcut pattern of Appendix~\ref{app:osworld-human}.

The same pattern holds at the \stepBucket-step bucket used for Table~\ref{tab:rq1-perm}. There A3 correlates $\corrAThreeTraceLenFifteen$ with trace length while DTW correlates $\corrDtwTraceLenFifteen$, so DTW behaves the same way across budgets.

Because A3 largely reflects trace length while DTW does not, we report both measures. The human evaluations (Section~\ref{sec:rq-human}) find that human preference follows the length-sensitive measure and, at equal length, does not follow DTW. Section~\ref{sec:rq-views} discusses what each measure captures.

\subsection{Failure Bottlenecks}
\label{sec:eval-rq4}

Qualitative case studies illustrate what the process metrics expose about specific agent behaviors.

The first case revisits the Amazon-privacy task \texttt{chrome/7b6c7e24}. AutoGLM scores A3 of $1$ on a three-state trace. It opens the clear-browsing-data dialog with a keyboard shortcut and confirms it, so its trace holds a single state beyond the ideal path. The OpenCUA-A3B variant on the same task records A3 of $15$ on a fifteen-state trace. The trace logs show the agent repeatedly opening the Chrome menu, visiting amazon.com and typing search queries before it clears the data. The distance from ideal A3 separates the two behaviors, which the pass-or-fail result rates as equivalent.

The second case is a Chrome bookmark task \texttt{chrome/ae78f875} where the \osworldv{} checker fails seven agents. The bottleneck signal stratifies the seven into three groups that the pass-or-fail result collapses into one. Doubao-1.5, OpenCUA-Qwen2-7B, and UI-TARS-1.5-7B-v1 stop at the first dominator milestone with D1 of $16.7\%$ and bottleneck \texttt{s1}, so they never reached the bookmarks dropdown. UI-TARS-0717 and Kimi-VL reach the dropdown and stop at \texttt{s2} with D1 of $33.3\%$. Both Claude variants reach the bookmark-edit dialog and stop at \texttt{s8} with D1 of $66.7\%$, two milestones deeper than the second group. A practitioner debugging the bookmark task learns from the D1 distribution that the Claude family understands the dialog flow and probably fails on a UI detail, whereas the first group's failure is a much earlier discovery problem. The OSWorld score for all seven is the same single $0$.

The bottleneck node and partial-credit score locate a failure at a specific milestone, turning a single fail bit into a structural diagnosis that distinguishes near-misses from early-discovery failures on the same task.

At the corpus level the bottleneck separates three outcomes. Of the \nFailSplit{} failing traces at \stepBucket{} steps \fracFailStart{} are first-milestone failures that never advance past the initial state, \fracFailPartway{} stop partway through the dominator sequence, and \fracFailAll{} are end-of-path failures that traverse the entire dominator sequence but end in a state the \osworldv{} checker rejects. The split differs across families. Most AutoGLM failures never get past the initial state whereas UI-TARS failures spread across all three outcomes and include the most partway stops. A finer taxonomy of mid-sequence failures needs per-trace LLM summaries that the pipeline does not yet emit, and we leave it to future work.

\subsection{Task-Conditioning Ablation}
\label{sec:eval-rq5}

We ablate task conditioning on the \nTasks-task evaluation at \stepBucket{} steps. \textbf{No-task-conditioning} replaces the per-task LLM equivalence criteria with a generic ``are these screens functionally identical'' prompt. It isolates how task conditioning affects task admission, the merged-graph size $|V_G|$ and the dominator size $|V_D|$.

\begin{table}[t]
\centering
\small
\setlength{\tabcolsep}{4pt}
\begin{tabular*}{\linewidth}{@{\extracolsep{\fill}}lcc@{}}
\toprule
 & \textbf{Task-cond.} & \textbf{No-task-cond.} \\
\midrule
Tasks admitted             & \ablTotal/\ablTotal     & \ablAdmitted/\ablTotal \\
Mean merged size $|V_G|$   & \ablTCVGmean            & \ablGenVGmean \\
Mean dominator $|V_D|$     & \ablTCVDmean            & \ablGenVDmean \\
\bottomrule
\end{tabular*}
\caption{No-task-conditioning ablation that replaces the per-task equivalence criteria with a single generic prompt over the \ablTotal{} \stepBucket-step tasks. Graph sizes are averaged over the \ablAdmitted{} tasks that survive consensus under the ablation.}
\label{tab:rq5-ablation}
\end{table}

Removing task conditioning has two effects (Table~\ref{tab:rq5-ablation}). First, terminal calibration over-splits the candidate terminal states so badly that \ablDropped{} of \ablTotal{} tasks no longer form a consensus class of the required size and drop out of the evaluation entirely (\ablAdmitted/\ablTotal{} admitted). Second, on the surviving tasks the generic criteria keep cosmetically distinct but task-equivalent screens apart. The merged graph and above all the dominator tree inflate with spurious milestones, and mean $|V_D|$ rises from \ablTCVDmean{} to \ablGenVDmean{} (\ablVDbigger{} of \ablAdmitted{} tasks inflate by a mean of $\ablVDdelta$ milestones per task, and on \texttt{chrome/\ablExTask} the dominator tree grows from \ablExTCVD{} to \ablExGenVD{} ``mandatory'' states that are not in fact required). Task conditioning therefore keeps the reference from fragmenting into a long chain of task-irrelevant states.

\subsection{Robustness to Threshold and Holdout}
\label{sec:eval-rq7}

Two hyperparameters could drive the headline numbers. They are the consensus threshold $k$ (the minimum number of merged traces) and the choice of which consensus trace becomes the held-out positive.

\paragraph{Held-out positive coverage.} The held-out positive trace tests directly whether the reference is overfit to its merge set. For every admitted task one consensus passing trace is reserved from construction and then scored against the reference. The reference accepts \holdoutPosCovFiftyNum{} of \holdoutPosCovFiftyDen{} held-out positives at the 50-step budget (\holdoutPosCovFifty) and \holdoutPosCovFifteenNum{} of \holdoutPosCovFifteenDen{} at \stepBucket{} steps (\holdoutPosCovFifteen). Each task holds out its own consensus run rather than one global trace. The rate therefore aggregates over all \nTasksFifty{} (resp.\ \nTasks{}) folds and shows that the reference accepts most passing runs outside its merge set without having seen them.

\paragraph{Consensus-set size.} Rebuilding the references of the \nSweepTasks{} \stepBucket-step tasks with the largest dominator trees from exactly $N$ consensus traces for $N=3$--$10$ shows that the effect of adding traces is task-specific. On \nSweepFlat{} tasks the structure is already stable at $N{=}3$, and on the others it contracts, grows or varies with $N$. The per-task reference confidence score of Appendix~\ref{sec:eval-stats} is therefore a better handle than a single uniform threshold.

\paragraph{Leave-one-agent-out scoring.} Section~\ref{sec:rq-setup} describes LOAO scoring, which the main results use. Against in-sample scoring, in which every agent is scored against the full reference, the per-agent LOAO DTW ranking agrees at Spearman \loaoRhoFifty{} (Kendall \loaoTauFifty{}) at 50 steps and \loaoRhoFifteen{} (\loaoTauFifteen{}) at \stepBucket{} steps, and the A3 and $\Sopt$ rankings agree at \loaoAThreeRhoFifty{} and \loaoSoptRhoFifty{} at 50 steps (\loaoAThreeRhoFifteen{} and \loaoSoptRhoFifteen{} at \stepBucket{} steps). LOAO changes the ideal path behind A3 for few traces because the milestones of a task are shared by all its passers. Scoring only the \nonMergedN{} 50-step traces that were never merged into any reference is a noisier check because few such traces remain per agent. Their per-agent rankings correlate with the rankings over all traces at Spearman \nonMergedRhoDtwLoao{} for LOAO DTW (\nonMergedRhoDtw{} for in-sample DTW), \nonMergedRhoAThree{} for A3 and \nonMergedRhoSopt{} for $\Sopt$. Ten of the fifteen agents have only 5 to 21 such traces and about half of them end outside the consensus set, so LOAO over all traces is the main control.

\paragraph{DTW threshold.} The DTW state distance treats two screens as identical when the perceptual-hash distance is at most 8 and SSIM is at least 0.92. Sweeping the hash cutoff over $\{4, 8, 12\}$ and the SSIM cutoff over $\{0.88, 0.92, 0.96\}$, and removing the cutoff altogether, keeps the per-agent ranking at Spearman $\ge\thrRhoMinFifty$ at 50 steps and $\ge\thrRhoMinFifteen$ at \stepBucket{} steps against the default, for both in-sample and LOAO DTW. The merge thresholds of the visual tier are stricter on purpose, because they decide merges without an LLM, whereas the DTW cutoff only zeroes the cost of near-identical screens.

\paragraph{Clique consensus.} A connected component can join traces whose terminals were not judged equivalent to each other. Restricting each consensus set to a maximum clique of mutually equivalent terminals changes \cliqueChangedFifteen{} of \nTasks{} merge sets at \stepBucket{} steps and \cliqueChangedFifty{} of \nTasksFifty{} at 50 steps, depending on how ties between cliques are broken, and keeps the LOAO DTW ranking at Spearman \cliqueRhoFifteen{} and \cliqueRhoFifty{}. Requiring a clique of at least four traces for admission leaves \cliqueAdmFifteen{} and \cliqueAdmFifty{} tasks with ranking agreement \cliqueAdmRhoFifteen{} and \cliqueAdmRhoFifty{}.

\paragraph{Four agreeing traces.} Admitting only tasks with at least four agreeing traces leaves \fourTasksFifteen{} tasks at \stepBucket{} steps and \fourTasksFifty{} at 50 steps. The LOAO DTW ranking on this pool agrees with the full pool at Spearman \fourRhoLoaoFifteen{} and \fourRhoLoaoFifty{}, and the findings above hold on it. Removing an agent's own states raises DTW by \fourSelfAdv{} ($p<10^{-11}$ at both budgets), LOAO agrees with in-sample scoring at \fourLoaoVsPaperFifty{} at 50 steps and \fourLoaoVsPaperFifteen{} at \stepBucket{} steps, the threshold sweep stays at $\ge 0.99$, and agents still differ after length control ($p<10^{-13}$ at 50 steps and $p=0.002$ at \stepBucket{} steps). References from three agreeing traces therefore already support the evaluation.

\subsection{Trace-Length Independence of the Reference}
\label{sec:eval-rq10}

If the dominator tree is the task's mandatory milestone sequence then it should not depend on how long the agent was allowed to run. We test this by rebuilding the reference from each budget independently and comparing the two structures and their predictions.

The cross-bucket overlap is computed on the \nCrossBucketTasks{} tasks that are admitted to the evaluation at both 15 and 50 steps. We use the same equivalence pipeline of Section~\ref{sec:ground-truth} to map each 15-step dominator node to the most equivalent 50-step dominator node and report set-overlap statistics across the two trees.

\begin{table}[t]
\centering
\small
\setlength{\tabcolsep}{4pt}
\begin{tabular*}{\linewidth}{@{\extracolsep{\fill}}p{0.68\columnwidth}c@{}}
\toprule
\textbf{Structural quantity ($n=\nCrossBucketTasks$)} & \textbf{Value} \\
\midrule
Mean subsumption (15-step $\subseteq$ 50-step)         & \meanSubsumeFifteenInFifty{} \\
Mean coverage   (50-step $\subseteq$ 15-step)          & \meanCoverFiftyInFifteen{} \\
Mean Jaccard between the two trees                     & \meanJaccardCross{} \\
Identical trees in both directions                     & \nIdenticalDomTrees{} (\fracIdenticalDomTrees{}) \\
15-step longest path is a subsequence of 50-step's     & \nPathSubseq{} of \nCrossBucketTasks{} \\
\bottomrule
\end{tabular*}
\caption{Structural overlap between dominator trees built from the same task at the 15-step and 50-step buckets. Subsumption is the fraction of 15-step nodes that find an equivalent 50-step node under the same equivalence pipeline used during construction, and coverage is the reverse direction.}
\label{tab:rq10-structural}
\end{table}

Table~\ref{tab:rq10-structural} reports the structural overlap. The trees agree on most milestones with a mean Jaccard of \meanJaccardCross{}, and the longest path of the 15-step tree appears as a subsequence of the 50-step path on \nPathSubseq{} of \nCrossBucketTasks{} tasks. The strict-subsumption hypothesis that the 15-step tree should be entirely contained in the 50-step tree does not hold. It holds perfectly on \nPerfectFwdSubsume{} of \nCrossBucketTasks{} tasks and the reverse direction (50 $\subseteq$ 15) on \nPerfectRevSubsume{}.

The structural disagreement is partly explained by how many consensus passing traces fed each merge rather than by intrinsic differences in the task at different budgets. The number of consensus traces available at a bucket correlates \corrDomSizeConsFifteen{} with the resulting 15-step dominator-tree size (\corrDomSizeConsFifty{} at 50 steps), and the cross-bucket Jaccard correlates \corrJaccardMinCons{} with the smaller of the two consensus-set sizes. Few-trace merges produce chain-like PTAs whose dominator analysis overcounts mandatory states. The inflated 15-step trees on the few tasks with low 15-step pass rates reflect this effect.

\begin{table}[t]
\centering
\small
\setlength{\tabcolsep}{4pt}
\begin{tabular*}{\linewidth}{@{\extracolsep{\fill}}lcc@{}}
\toprule
\textbf{Trace bucket} & \textbf{Native reference} & \textbf{Cross-bucket reference} \\
\midrule
15-step traces         & \nativeFifteenAcc{}  & \crossFifteenAcc{} \\
50-step traces         & \nativeFiftyAcc{}    & \crossFiftyAcc{} \\
\bottomrule
\end{tabular*}
\caption{Outcome-agreement accuracy against the \osworldv{} checker when the trace and the reference come from the same or different step budgets. Cross-bucket accuracy differs from native by \mbox{1.3--5.5\,pp}, and \fracFlippedPredictions{} of (trace, agent) predictions flip when the reference bucket is swapped.}
\label{tab:rq10-functional}
\end{table}

Table~\ref{tab:rq10-functional} tests whether the structural disagreement changes evaluation outcomes. It swaps the reference bucket on the same trace and reports accuracy against the \osworldv{} checker. Cross-bucket accuracy differs from native by \mbox{1.3--5.5\,pp}. The effect is asymmetric. Traces at 50 steps scored against the 15-step reference do slightly better than native (\crossFiftyAcc{} vs \nativeFiftyAcc{}) while 15-step traces scored against the 50-step reference lose about \mbox{5.5\,pp}. Across the cross-direction set \fracFlippedPredictions{} of (trace, agent) predictions flip when the reference bucket is swapped. This is the rate at which structural divergence changes an outcome.

The dominator-tree reference is approximately trace-length-independent. The two budgets agree on most milestones (mean Jaccard \meanJaccardCross{}, identical in \fracIdenticalDomTrees{} of \nCrossBucketTasks{} tasks), and evaluating with a reference built at the other budget changes outcome-agreement accuracy by at most \mbox{6.1\,pp}. Consensus-set size at construction time partly explains the residual divergence, and the sample-size sweep of Appendix~\ref{sec:eval-rq7} shows that the rest is task-specific rather than purely an $N$ effect. Some tasks therefore carry intrinsic dominator ambiguity at short budgets, and per-task confidence (Appendix~\ref{sec:eval-stats}) handles them better than a single uniform threshold.

\section{Additional Related Work}
\label{app:related}
Computer-use and web-agent benchmarks score agents by the terminal state of the environment. OSWorld~\cite{xie2024osworld} runs agents against a virtual desktop and checks whether each task's outcome predicate holds at the end of the run. WebArena~\cite{zhou2024webarena} similarly grades web agents by whether a goal-checking function returns success after the trajectory completes. Both collapse a long trajectory into a single pass-or-fail bit that hides whether two agents with the same outcome behaved differently at intermediate steps. Unlike these benchmarks, \toolname{} scores the trajectory itself against a learned reference model rather than only the terminal state.

A second line of work checks runtime behavior against a structural reference. Record-and-replay testing reuses a captured trace as the oracle and flags any divergence, as in record/replay tools for web applications~\cite{memon2016recordreplay}. Model-based testing derives test obligations from an explicit specification or extended finite-state machine, as in practical MBT~\cite{utting2007practicalMBT} and EFSM inference~\cite{walkinshaw2016efsmInference}. Automata learning treats traces as samples from an unknown language and recovers a model in the limit, ranging from $L^{*}$~\cite{angluin1987learning} to mining call sequences from execution logs~\cite{krka2014mining, avellaneda2018fsmLong}. Compiler analyses use dominator trees~\cite{lengauer1979fast, cooper2001simple} to identify nodes that every path through a control-flow graph must visit. These methods need a hand-written specification, source-level access or an exact replay match, whereas \toolname{} infers a generalized state machine from a few passing traces and uses the dominator tree to score new traces by how far the agent got and how much of the necessary structure they cover.

\section{Generality and Applications}
\label{sec:discussion}
\subsection{Use on Other Benchmarks}
\label{sec:cross-env}

\toolname{} takes only a set of passing traces and a per-task instruction, and neither the reference construction nor the metric definitions depend on OSWorld. The visual and semantic equivalence tiers read whatever per-step state representation a trace provides, while the merger, terminal calibration, holdout and dominator extraction operate on the resulting graph. Applying \toolname{} to another sequential-agent benchmark therefore needs a trace loader and an equivalence check for that benchmark's state representation.

\subsection{Downstream Applications}
\label{sec:downstream}

The process metrics are scoring signals as well as diagnostics, and two applications consume them directly. We sketch both and leave their empirical evaluation to future work.

\paragraph{Trace curation for imitation learning.} Open-source imitation pools currently filter only on the binary OSWorld outcome. The same pool can instead be re-scored by $\Sopt$ and the most economical fraction surfaced for supervised fine-tuning. We hypothesize that a student trained on the high-$\Sopt$ subset exhibits lower mean A3 on held-out tasks at matched or improved pass rate because cleaner trajectories teach a tighter observation-to-action mapping. This reframes data curation from an outcome filter to a trajectory-economy filter, and the curation signal is the per-trace score \toolname{} already produces.

\paragraph{Milestone-dense reward shaping.} The partial-credit metric $D1$ is monotonic in dominator-milestone progress along a trace, so treating $\Delta D1$ as a per-step reward yields a dense signal on tasks for which the \osworldv{} checker provides only a terminal-state bit. If the sparse reward $r_T = \mathbb{1}[\text{pass}]$ is replaced (or augmented) by $r_t = D1(\text{trace}[0{:}t]) - D1(\text{trace}[0{:}t{-}1])$ then long-horizon credit assignment decomposes into segment-by-segment problems that each end at the next mandatory milestone. The dominator tree thus supplies automatically derived reward shaping~\cite{ng1999policy} without per-step human labels, and the structure used for evaluation doubles as a training signal.

\end{document}